\pdfoutput=1
\documentclass[letterpaper]{article}
\usepackage[preprint]{aaai2027}
\usepackage[hyphens]{url}
\usepackage{graphicx}
\usepackage{natbib}
\usepackage{caption}
\usepackage{amsmath}
\usepackage{amssymb}
\usepackage{algorithm}
\usepackage{algorithmic}
\usepackage{booktabs}
\usepackage{multirow}
\usepackage{listings}

\newcommand{\up}[1]{\,{\scriptsize$\uparrow$#1}}
\newcommand{\dn}[1]{\,{\scriptsize$\downarrow$#1}}

\title{MorphFlow: Dynamic Test-Time Topology Optimization for Agentic Workflow Orchestration}
\author{
    Liguang Liu\textsuperscript{\rm 1},
    Daoyuan Li\textsuperscript{\rm 1},
    Jiawen Kang\textsuperscript{\rm 1}\corresponding,
    Zuyuan Yang\textsuperscript{\rm 1}\corresponding,
    Xiaohuan Li\textsuperscript{\rm 2},
    Shengli Xie\textsuperscript{\rm 1}
}
\affiliations{
    \textsuperscript{\rm 1}School of Automation, Guangdong Provincial Key Laboratory of Intelligent Systems and Optimization Integration,\\
    Guangdong University of Technology, Guangzhou, 510006, China\\
    \textsuperscript{\rm 2}School of Information and Communication, Guilin University of Electronic Technology, Guilin, China\\
    liuliguang1@mails.gdut.edu.cn, daoyuanli0914@aliyun.com, kavinkang@gdut.edu.cn,\\
    zuyuangdut@aliyun.com, lxhguet@guet.edu.cn, shlxie@gdut.edu.cn
}

\begin{document}
\pagestyle{plain}

\maketitle
\thispagestyle{plain}

\begin{abstract}
Agentic workflow orchestration has emerged as a promising paradigm for
improving LLM-based multi-agent systems, yet adapting workflow topology to
individual queries remains challenging. Existing workflow search methods
commonly optimize reusable structures at the dataset level, while
query-adaptive orchestration must balance flexible topology modification
with the constraints required for reliable execution. We propose MorphFlow, a
reinforcement learning-based framework that treats workflow orchestration as
Test-Time Topology Optimization over executable directed acyclic graphs. The
key idea is validity-aware graph morphing. Rather than building workflows from scratch,
MorphFlow refines existing graphs through typed atomic edit operations, with executability enforced by validity-aware screening and final-candidate selection.
A compact masked Dueling-DQN policy is trained offline from execution feedback
and paired with a population of high-performing graphs, forming a reusable
topology prior. For inference, MorphFlow starts from this prior and performs a
small number of graph-editing steps under a task-specific optimization trigger, using
execution signals to select the final workflow. MorphFlow achieves 80.64\% average performance across five benchmarks, outperforming all compared baselines. Its
3.48\,MB trainable editing policy requires no LLM calls during graph rollout and
can be reused without retraining across heterogeneous execution backbones,
while remaining on the accuracy--inference-cost frontier.
\end{abstract}


\section{Introduction}
\label{sec:intro}

The emergence of Large Language Models (LLMs) has enabled autonomous agents that are increasingly organized into structured workflows combining generation, aggregation, verification, and repair \cite{wu2023autogen,khattab2023dspy,hong2023metagpt,qian2023chatdev,li2023camel}. Such workflows can outperform isolated model calls, but their topology and interaction protocols are often manually designed, an inflexible paradigm that is difficult to adapt across diverse tasks and queries.

Automated agentic workflow orchestration reduces this design burden, but existing approaches make different compromises between adaptability and execution reliability. \emph{Dataset-level reusable workflow optimization} discovers strong workflows or agentic systems for repeated use \cite{zhang2024aflow,hu2025automated}, which may waste computation on simple queries while providing insufficient reasoning or verification depth for complex ones. \emph{Architecture selection} adapts per query by sampling a structure from a predefined architecture space \cite{zhang2025maas}, but the query-specific workflow must belong to that space, a coarse selection rather than a fine-grained refinement of executable topology. Even more adaptive, \emph{generative topology orchestration} constructs a query-dependent team, communication graph, or workflow topology \cite{li2025argdesigner,wang2026agentconductor,zhang2026flowsteer}. These generative methods differ substantially in representation and execution constraints, yet any produced topology must pass parsing, type checking, and compilation before execution, making executability an additional concern. Since validation failures are costly and require regeneration, the generative methods often impose routing rules, templates, or handcrafted constraints to increase the likelihood of producing valid structures, which in turn limit query-level adaptation. Efficiency-oriented topology simplification such as AgentDropout and AgentPrune \cite{wang2025agentdropout,zhang2024cutcrapeconomicalcommunication} primarily removes redundant components from an existing topology rather than actively constructing the verification, aggregation, or repair structure a query may need. This causes a central challenge: how can an orchestrator flexibly adapt workflow topology per query while remaining grounded in executable structures?

We solve this challenge by designing MorphFlow, a reinforcement learning (RL)-based framework that formulates query-level workflow adaptation as a dynamic Test-Time Topology Optimization (TTO) process over executable Directed Acyclic Graphs (DAGs). Rather than constructing an entire workflow specification for each query, MorphFlow starts from a reusable topology prior and applies a bounded sequence of atomic graph edits: inserting, forking, merging, pruning, replacing, and reconfiguring operators. Offline policy learning trains a graph-editing policy from workflow execution feedback alongside a population of high-performing graphs forming the reusable prior. At test time, the frozen policy refines an initialized graph under a small edit budget gated by task-specific triggers, and finalized candidates are ranked by inference-available, label-free execution signals. Typed operator interfaces, validity-aware action screening, and safe final selection ensure that an invalid candidate cannot be returned as the selected workflow, reducing the fragility that structural adaptation can otherwise introduce.

MorphFlow learns from graph-editing trajectories with execution feedback, acquiring a policy that decides when to stop, prune redundant structure, or expand the workflow with verification and repair. This edit-based formulation enables fine-grained per-query structural adaptation without expensive workflow search from scratch. Across five benchmarks in mathematical reasoning, code generation, and reading comprehension, MorphFlow achieves $80.64\%$ average performance, ranks first on four benchmarks, and maintains a favorable accuracy--cost trade-off; in the evaluated structural error analysis on MBPP it returns no structurally invalid workflow, while the compared generative-orchestration baseline exhibits several topology-induced failures.

Our main contributions are summarized as follows:
\begin{itemize}
\item \textbf{Validity-aware executable graph morphing.}
We introduce MorphFlow, an edit-based orchestration framework that learns a
reusable topology prior offline and performs validity-aware, query-conditioned
graph optimization using typed atomic operations and inference-available signals,
so that valid executable workflows are returned.

\item \textbf{Test-Time Topology Optimization.}
We formulate query-level workflow adaptation as Test-Time Topology
Optimization over DAGs, which allocates test-time computation per
query through bounded structural optimization of the workflow topology rather than
dataset-level search or selection from a predefined architecture space.

\item \textbf{Lightweight and reusable orchestration.}
MorphFlow amortizes costly workflow optimization into a compact 3.48\,MB
trainable graph-editing policy whose test-time rollouts require no LLM calls.
Empirically, the same policy and topology prior can be reused without retraining
across heterogeneous execution backbones, while maintaining a favorable
accuracy--inference-cost trade-off.
\end{itemize}

\begin{figure}[t]
\centering
\includegraphics[width=\columnwidth]{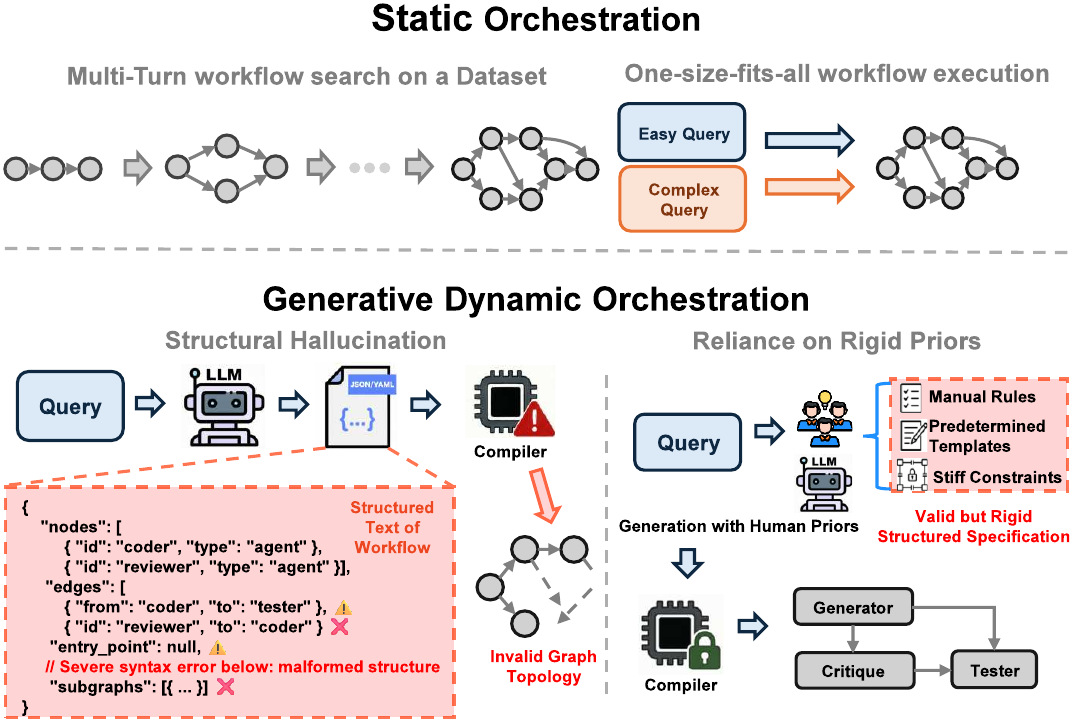}
\caption{Comparison of existing workflow orchestration paradigms. Static orchestration lacks query-level adaptation, whereas generative dynamic orchestration may yield non-executable topologies or rely on restrictive structural priors.}
\label{fig:motivation}
\end{figure}

\section{Related Work}
\label{sec:related}

\noindent\textbf{Reusable Workflow Optimization and Architecture Selection.}
A growing body of work automates the design of agentic systems by optimizing
prompts, operators, control flows, or workflow programs. GPTSwarm, ADAS, AFlow,
and AgentSquare search for reusable agent compositions or programs that
maximize aggregate performance over a training set
\cite{zhuge2024gptswarm,hu2025automated,zhang2024aflow,shang2024agentsquare}.
These approaches reduce manual workflow engineering, but their optimized
designs target repeated use across queries. MaAS
introduces query-conditioned adaptation by sampling an architecture from a
learned agentic supernet \cite{zhang2025maas}; its adaptation is therefore
selection-based, as the query-specific workflow must belong to a predefined
architecture space. MorphFlow instead learns how to modify an executable
workflow through atomic graph edits, allowing its topology to be refined at
test time rather than only reused or selected.

\noindent\textbf{Query-Adaptive and Generative Topology Orchestration.}
Another line of work constructs task-dependent agent teams, communication graphs,
or workflows. AutoAgents generates specialized teams and collaboration plans
\cite{chen2023autoagents}; ARG-Designer autoregressively constructs
collaboration graphs from an extensible role pool \cite{li2025argdesigner}; and
AgentConductor produces difficulty-aware interaction topologies with an
LLM-based orchestrator \cite{wang2026agentconductor}. Most closely related,
FlowSteer iteratively edits workflows through interaction with an executable
canvas \cite{zhang2026flowsteer}. AgentPrune and AgentDropout instead improve
efficiency by removing redundant links or agents
\cite{zhang2024cutcrapeconomicalcommunication,wang2025agentdropout}. MorphFlow
refines an initialized executable graph using a compact value-based policy over
a discrete, typed, compiler-compatible action space, with validity-aware masking
and bounded test-time rollouts that require no LLM calls during editing.

\section{Methodology}
\label{sec:method}

\begin{figure*}[t]
\centering
\includegraphics[width=\textwidth]{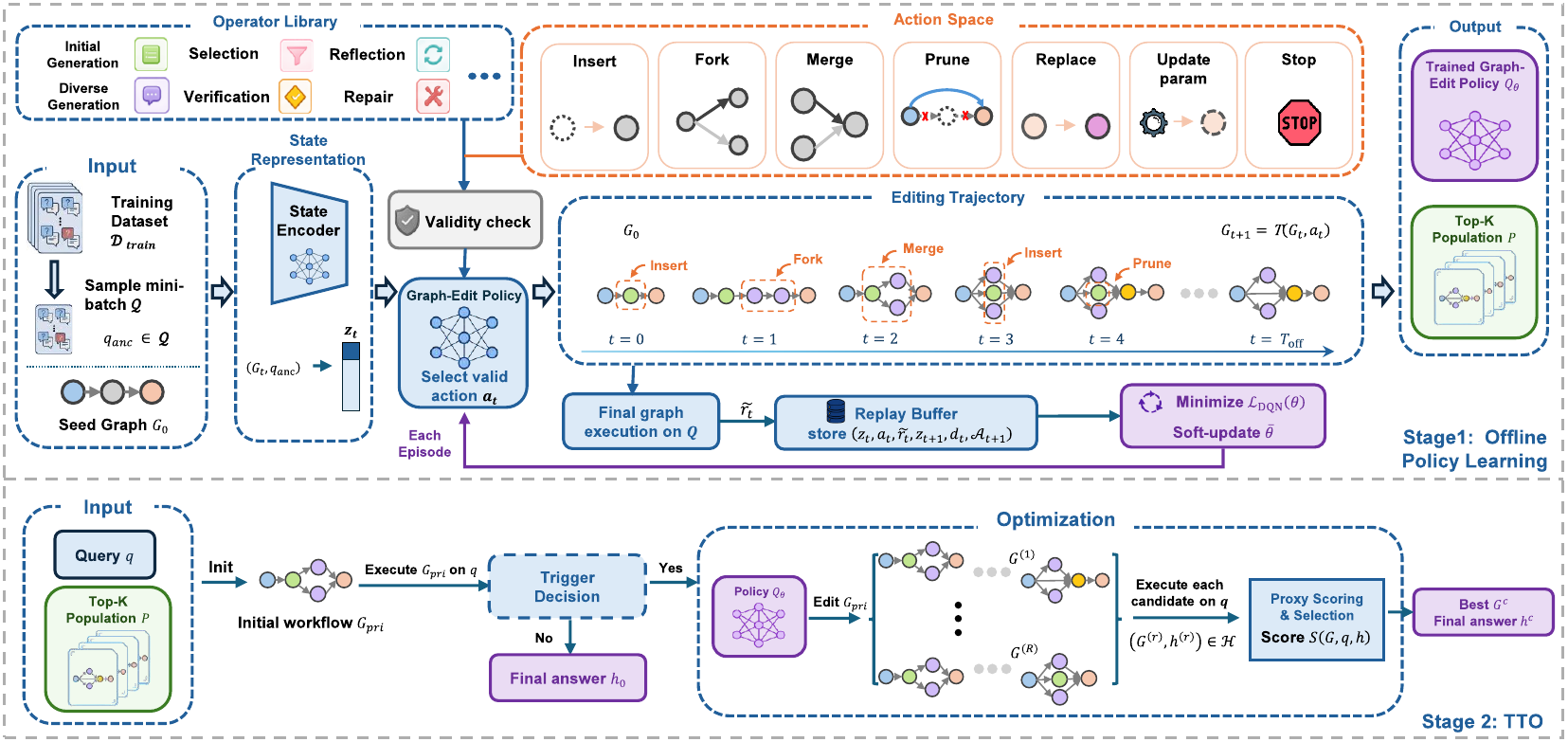}
\caption{Overview of MorphFlow. Stage 1 learns a validity-aware graph-editing policy and retains top-K executable workflows as priors. Stage 2 executes the best prior, conditionally generates bounded workflow edits, and returns the highest-scoring feasible candidate based on test-time execution feedback.}
\label{fig:overview}
\end{figure*}

MorphFlow consists of an offline policy-learning stage and a test-time
optimization stage (Figure~\ref{fig:overview}). The offline stage learns a
query-conditioned graph-editing policy from workflow executions and
retains top-$K$ executable workflows as a population
$\mathcal{P}$. For inference, MorphFlow executes the highest-ranked graph from the prior,
triggers optimization when needed, and applies the frozen policy for at most
$T_{\mathrm{test}}$ edits. Only finalized graphs are compiled and executed, and
a candidate is accepted according to inference-available execution feedback and
difficulty-aware topology expansion.

\subsection{Executable Graph Editing}
\label{sec:graph-editing}

\paragraph{Executable workflows.}
Following graph-based formulations of language-agent systems, such as
GPTSwarm \cite{zhuge2024gptswarm}, we represent an agentic workflow as an
attributed directed acyclic graph $G=(V,E)$. Nodes are typed operators, where each
operator wraps an LLM call or deterministic program such as a code executor or answer
extractor. Edges encode data or control dependencies, and operator configurations
are stored as node attributes. Unlike dataset-level prompt and connectivity
optimization, MorphFlow performs query-conditioned edits over typed and
compiler-compatible executable graphs. A graph is \emph{executable} when it has valid start and end nodes,
is acyclic, respects the node budget, and has type-compatible interfaces along every
edge. It must also belong to the series--parallel structures supported by the compiler.
A compiler maps an executable graph to a runnable workflow, and
its execution returns the task output and diagnostic feedback used for
training and selection. Given a query $q$, MorphFlow does not search this
combinatorial space directly, which requires executing a full workflow to
evaluate each candidate. Instead, it starts from an existing executable graph and
reaches a query-specific workflow through a small number of edits. The operator
catalogue, type interfaces, and prompt templates are given in Appendix~\ref{sec:supp_operators};
reachability and feasibility details are provided in Appendix~\ref{sec:supp_reachability}.

\paragraph{Atomic edits.}
The editing process operates on states $(G_t,q)$, where $G_t$ is the current
graph and $q$ is the query. The policy selects an edit $a_t$,
producing $G_{t+1}=T(G_t,a_t)$. During training $q$ is the episode's anchor
query and at inference the test query. The edit library contains Insert, Fork,
Merge, Prune, Replace, UpdateParam, and Stop, and each non-Stop action specifies
a target node together with a grounded operator, connection template, or
parameter value. Stop leaves the graph unchanged and ends the trajectory.
Together these edits support sequential refinement, parallel generation,
aggregation, verification, and repair, so the policy edits within a structured,
compiler-compatible graph space.

\paragraph{Validity-aware editing.}
Before action selection, a low-cost pre-screen constructs $\mathcal{A}_t$ by
removing edits that clearly violate local type-grammar, operand-signature, or node-budget
constraints without materializing every candidate graph (Appendix~\ref{sec:supp_feasibility} details the three-layer feasibility mechanism). The selected edit is
then fully checked for acyclicity, type consistency, and compiler compatibility;
a failed edit leaves the graph unchanged and results in a penalized self-loop in
the training trajectory, consuming one step of the edit budget. Stop is always included in $\mathcal{A}_t$ and participates in $\epsilon$-greedy selection. Selecting it ends the trajectory and finalizes the current graph. Reaching the edit horizon also triggers automatic finalization.
At test time, finalized graphs undergo validation, compilation,
execution, and output parsing before selection, ensuring that
structurally invalid edited candidates cannot replace the prior.

\begin{figure}[t]
\centering
\includegraphics[width=\columnwidth]{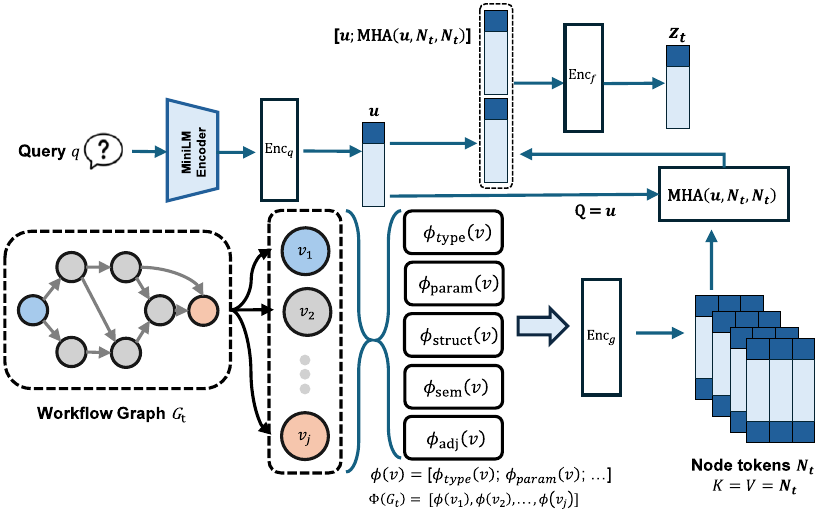}
\caption{Query-conditioned workflow encoder. The workflow graph is encoded into node tokens $N_t$, which are attended by the query embedding $u$, and the resulting graph context is fused with $u$ to produce $z_t$.}
\label{fig:encoder}
\end{figure}

\paragraph{Query-conditioned policy.}
The query is constant along a trajectory, so it is encoded once and attends to
the current graph structure $G_t$ (Figure~\ref{fig:encoder}):
\begin{equation}
\label{eq:encoder}
\begin{aligned}
u &= \mathrm{Enc}_q(q), \qquad
N_t = \mathrm{Enc}_g(G_t),\\
z_t &= \mathrm{Enc}_f\!\left([\,u;\ \mathrm{MHA}(u,N_t,N_t)\,]\right).
\end{aligned}
\end{equation}
Here $\mathrm{MHA}(\cdot)$ denotes multi-head cross-attention \cite{vaswani2017attention} with the query as its query vector, and $N_t \in \mathbb{R}^{|V(G_t)| \times d_h}$ is the encoded node representations, with $d_h$ being the hidden dimension.
Each node $v$ is represented by concatenating five features,
where $\phi_{\text{type}}(v)$ is a one-hot node category, $\phi_{\text{param}}(v)$ holds normalized operator settings, $\phi_{\text{struct}}(v)$ stores in/out-degree and normalized topological position, $\phi_{\text{sem}}(v)$ is a sentence embedding of the operator's textual role description, and $\phi_{\text{adj}}(v)$ marks local outgoing (successor) connections over the padded order.
The node sequence is ordered topologically and padded to a maximum size, and the
fused representation $z_t$ is passed to the Dueling-DQN head. The sentence embeddings use a frozen \texttt{all-MiniLM-L6-v2} Sentence-Transformer \cite{reimers2019sentencebert,wang2020minilm} with dimension $D=384$, while the policy network hidden dimension is $d_h=256$.

\subsection{Offline Policy Learning}
\label{sec:offline-rl}

We train a query-conditioned graph-editing policy using masked Dueling-DQN
\cite{mnih2015humanlevel,wang2016dueling,van2016deep}, adapted to a
state-dependent feasible action space where graph validity constraints motivate
masking in both behavior selection and target construction. Each episode samples a query minibatch
$\mathcal{Q}\subset\mathcal{D}_{\mathrm{train}}$, initializes a seed graph
$G_0$, and applies at most $T_{\mathrm{off}}$ edits, stopping early on Stop. The
policy is conditioned on an anchor query $q_{\mathrm{anc}}\in\mathcal{Q}$,
matching the single-query interface at inference, while the finalized graph
is evaluated over the full minibatch (see Appendix~\ref{sec:supp_query_reward} for ablations on query conditioning and reward granularity).

\paragraph{Reward.}
Let $G_*$ denote the finalized workflow graph. It is executed over $\mathcal{Q}$, and
its terminal reward is
\begin{equation}
\label{eq:terminal-reward}
\begin{aligned}
R_{\mathrm{term}}
={}&
U(G_*;\mathcal{Q})
+\lambda_{\mathrm{imp}}
\mathbf{1}\!\left[U(G_*;\mathcal{Q})>U(G_0;\mathcal{Q})\right]\\
&-\lambda_{\mathrm{rel}}
\mathbf{1}\!\left[\eta(G_*)<\eta_{\min}\right]
-\lambda_{\mathrm{bill}}\,C(G_*)\\
&-\lambda_V\!\left[|V(G_*)|-N_0\right]_+
-\lambda_E\!\left[|E(G_*)|-E_0\right]_+,
\end{aligned}
\end{equation}
where $[x]_+=\max(0,x)$ denotes the positive part. Here $U$ is the minibatch task
metric, $\eta$ is the fraction of queries that compile, execute, and parse, $\eta_{\min}$ is a reliability threshold, and $C$ is the LLM token cost.
$\lambda_{\mathrm{imp}}$ rewards improvement over the seed,
$\lambda_{\mathrm{rel}}$ penalizes low reliability when $\eta<\eta_{\min}$,
$\lambda_{\mathrm{bill}}$ weights the token cost, and $\lambda_V$ and
$\lambda_E$ penalize graph growth beyond the soft size thresholds $N_0$ and
$E_0$ for nodes and edges, respectively. The per-step
environment reward is
\begin{equation}
\label{eq:reward}
r_t=
\begin{cases}
-\lambda_{\mathrm{val}},
& \text{if the selected edit fails validation},\\[2pt]
R_{\mathrm{term}},
& \text{if the trajectory terminates normally},\\[2pt]
0,
& \text{otherwise}.
\end{cases}
\end{equation}
where $\lambda_{\mathrm{val}}$ is the penalty for invalid edits (a self-loop that consumes one step). Only the terminal transition carries $R_{\mathrm{term}}$. Reaching the horizon on an invalid edit terminates with $-\lambda_{\mathrm{val}}$ without executing for $R_{\mathrm{term}}$.

\paragraph{Credit assignment.}
Let $t^{\prime}$ denote the terminal step of the trajectory. Because the terminal signal is observed only at $t^{\prime}$, we propagate it backward to
earlier transitions using exponential decay that assigns higher credit to recent edits:
\begin{equation}
\label{eq:densified-reward}
\tilde{r}_t=
\begin{cases}
r_t+\kappa^{\,t^{\prime}-t}\,r_{t^{\prime}},
& t<t^{\prime},\\[2pt]
r_{t^{\prime}},
& t=t^{\prime},
\end{cases}
\qquad 0<\kappa<1.
\end{equation}
This densification improves credit assignment for sparse terminal rewards in short-horizon editing trajectories; $\tilde{r}_{t^{\prime}} = r_{t^{\prime}}$ applies no further propagation at the terminal step itself.

\paragraph{Action indexing and policy update.}
Each action indexes an (edit-type, target-node) pair over the topologically ordered node sequence, padded to a maximum size; the grounded action space and index scheme are detailed in Appendix~\ref{sec:supp_action_space}. We train a masked Dueling-DQN
\cite{wang2016dueling} using Double-DQN targets \cite{van2016deep} and an
$\epsilon$-greedy behavior policy that selects only from the pre-screened set
$\mathcal{A}_t$. The Q-value for state $z_t$ and action index $a$ decomposes as
\begin{equation}
\label{eq:dueling}
Q_\theta(z_t,a) = V_\theta(z_t) + A_\theta(z_t,a) - \frac{1}{|\mathcal{A}_t|}\sum_{a'\in\mathcal{A}_t} A_\theta(z_t,a'),
\end{equation}
where $V_\theta$ and $A_\theta$ are the value and advantage streams. We adapt the
standard dueling aggregation by centering the advantage stream over the
state-dependent feasible action set $\mathcal{A}_t$. The masked Double-DQN
target and loss are
\begin{equation}
\label{eq:ddqn}
\begin{aligned}
a^*
&=
\arg\max_{a'\in\mathcal{A}_{t+1}}
Q_\theta(z_{t+1},a'),\\
y_t
&=
\tilde{r}_t+\gamma(1-d_t)
Q_{\bar{\theta}}(z_{t+1},a^*),\\
\mathcal{L}_{\mathrm{DQN}}(\theta)
&=
\mathbb{E}_{\mathcal{B}}
\left[
\ell_{\mathrm{Huber}}
\left(Q_\theta(z_t,a_t)-y_t\right)
\right],
\end{aligned}
\end{equation}
where $Q_\theta$ and $Q_{\bar{\theta}}$ are the online and target networks,
$\gamma$ is the discount factor, $d_t$ is the terminal flag, $\ell_{\mathrm{Huber}}$ is the Huber loss, and $\mathcal{B}$ is the replay buffer. $a^*$ is
evaluated only for non-terminal transitions. The mask $\mathcal{A}_{t+1}$
applies to both behavior selection and target construction, ensuring that only a pre-screened action can be selected as the best next action.

\paragraph{Population.}
$\mathcal{P}$ is a global population maintained across episodes. Each valid terminal graph is evaluated on a
fixed population-ranking batch $\mathcal{Q}_{\mathrm{pop}}$ and becomes eligible
when
$U(G_*;\mathcal{Q}_{\mathrm{pop}})
\ge U(G_0;\mathcal{Q}_{\mathrm{pop}})$.
The top-$K$ eligible graphs are retained in $\mathcal{P}$. Population ranking uses task utility
alone, making graphs from different episodes comparable. At the start of each episode, the seed graph $G_0$ is sampled from $\mathcal{P}$ according to
\begin{equation}
\label{eq:pop-sample}
p(G) = (1-\rho) \frac{\exp(\alpha \bar{U}(G))}{\sum_{G'\in\mathcal{P}}\exp(\alpha\bar{U}(G'))} + \rho \frac{1}{|\mathcal{P}|},
\end{equation}
where $\bar{U}(G) = U(G;\mathcal{Q}_{\mathrm{pop}})$ is normalized to $[0,1]$ via min-max scaling across $\mathcal{P}$, $\alpha>0$ is the softmax temperature controlling how sharply sampling favors high-utility graphs, and $\rho\in[0,1]$ mixes this distribution with a uniform one for exploration. The population is initialized with a minimal $3$-node, $2$-edge single-operator seed workflow (\texttt{Start\,$\to$\,Solver\,$\to$\,End}). Reward coefficients are given in Appendix~\ref{sec:supp_hyper}.

\begin{algorithm}[t]
\caption{Offline Policy Learning}
\label{alg:offline}
\begin{algorithmic}[1]
\STATE Initialize $Q_\theta$, target $Q_{\bar\theta}$, buffer $\mathcal{B}$, population $\mathcal{P}$
\FOR{each episode}
    \STATE Sample seed $G_0\sim p(G)$, minibatch $\mathcal{Q}$, anchor $q_{\mathrm{anc}}$; set $G\gets G_0$, $\tau\gets\emptyset$
    \FOR{$t=0$ to $T_{\mathrm{off}}-1$}
        \STATE Encode $z_t$; pre-screen $\mathcal{A}_t$; select $a_t\in\mathcal{A}_t$ via $\epsilon$-greedy
        \STATE Append transition $(z_t,a_t)$ to $\tau$ (per-step $r_t$ by Eq.~\eqref{eq:reward}, terminal $R_{\mathrm{term}}$ filled during densification); \textbf{break} if $a_t=\textsc{Stop}$; else $G\gets T(G,a_t)$ if valid
    \ENDFOR
    \STATE If the trajectory ends normally, evaluate $R_{\mathrm{term}}$ and, when $U(G_*;\mathcal{Q}_{\mathrm{pop}})\ge U(G_0;\mathcal{Q}_{\mathrm{pop}})$, set $\mathcal{P}\gets\operatorname{TopK}(\mathcal{P}\cup\{G_*\})$
    \STATE Otherwise retain terminal $-\lambda_{\mathrm{val}}$ and skip execution
    \STATE Densify $\tau$; push to $\mathcal{B}$; update $\theta$; soft-update $\bar\theta$
\ENDFOR
\STATE \textbf{return} $Q_\theta$, $\mathcal{P}$
\end{algorithmic}
\end{algorithm}

\subsection{Test-Time Topology Optimization}
\label{sec:tto}

For a query $q$, MorphFlow executes the highest-ranked graph $G_{\mathrm{pri}}\in\mathcal{P}$, the prior workflow,
to obtain the prior output $h_0$. Optimization is triggered by task-specific fixed rules. For code generation, it triggers on failed executable
checks (compilation, entry-point, or a single example test case). For mathematical reasoning and reading comprehension, where
no comparable oracle exists, it is enabled by default. When active, the frozen policy generates $R$ rollouts of at most
$T_{\mathrm{test}}$ edits ($R=1$ greedy by default; otherwise stochastic selection with $R>1$ yields
diverse candidates). Rollouts manipulate graph objects without LLM
calls. Only finalized graphs are validated, compiled, executed, and parsed.

\paragraph{Candidate score.}
A candidate with output $h$ is scored by
\begin{equation}
\label{eq:tto-score}
\begin{aligned}
S(G,q,h)
={}&
\hat{U}(G,q,h)
-\lambda_{\mathrm{tok}}C(G,q)\\
&+
\bigl(\lambda_d\hat{d}(q)-\beta\bigr)
\left[|V(G)|-|V(G_{\mathrm{pri}})|\right]_+ .
\end{aligned}
\end{equation}
$\hat{U}$ is an inference-available proxy for output quality, evaluating only
feasible candidates that pass validation, compilation, execution, and parsing.
For code generation, $\hat{U}$ rewards example test pass rate and entry-point completeness;
for mathematical reasoning, it uses self-consistency across multiple samples;
for reading comprehension, it scores answer completeness and extraction confidence.
$C$ is the LLM token cost as in Eq.~\eqref{eq:terminal-reward} and
$\lambda_{\mathrm{tok}}$ weights it. The final term adjusts topology expansion
using a fixed text-only difficulty estimate $\hat{d}(q)\in[0,1]$ (a normalized
query length), where $\lambda_d$ scales the difficulty-driven adjustment
and $\beta$ is a fixed baseline penalty on each added operator: expansion is
rewarded only when $\lambda_d\hat{d}(q)>\beta$. Easy queries are thus biased
toward compact graphs, whereas harder queries may allocate additional operators,
so per-query compute allocation emerges from two opposing scalar terms. The proxy weights,
constants, and task-specific definitions of $\hat{U}$ are given in Appendix~\ref{sec:supp_hyper}.

\paragraph{Safe selection.}
Candidates failing the feasibility filter (validity, compilation,
execution, or output parsing) are discarded. If the prior executes successfully
and at least one valid candidate exists, a candidate replaces it only when its
score exceeds the prior score by a margin $\delta$. If the prior fails and at least one candidate is valid,
MorphFlow returns the highest-scoring valid candidate. If both the prior and all
candidates fail, it falls back to the prior output, so the query always receives
a response. An active query therefore requires one prior execution and
at most $R$ candidate executions.

\begin{algorithm}[t]
\caption{Test-Time Topology Optimization}
\label{alg:tto}
\begin{algorithmic}[1]
\REQUIRE query $q$, frozen policy $Q_\theta$, population $\mathcal{P}$
\STATE $G_{\mathrm{pri}}\gets$ highest-ranked graph in $\mathcal{P}$; execute for output $h_0$
\IF{trigger inactive}
    \STATE \textbf{return} $h_0$
\ENDIF
\STATE $\mathcal{H}\gets\emptyset$
\FOR{$r=1$ to $R$}
    \STATE $G\gets G_{\mathrm{pri}}$
    \FOR{$t=0$ to $T_{\mathrm{test}}-1$}
        \STATE Encode $z_t$; pre-screen $\mathcal{A}_t$; select $a_t=\arg\max_{a\in\mathcal{A}_t}Q_\theta(z_t,a)$
        \STATE \textbf{break} if $a_t=\textsc{Stop}$; else $G\gets T(G,a_t)$
    \ENDFOR
    \STATE Finalize $G$ for output $h$; if feasible, add $(G,h)$ to $\mathcal{H}$ with score $S(G,q,h)$ (Eq.~\eqref{eq:tto-score})
\ENDFOR
\STATE \textbf{return} $h_0$ if $\mathcal{H}=\emptyset$; else $(G^{\mathrm{c}},h^{\mathrm{c}})\gets\arg\max_{\mathcal{H}}S$
\STATE \textbf{return} $h^{\mathrm{c}}$ if $G_{\mathrm{pri}}$ is infeasible or $S(G^{\mathrm{c}})\ge S(G_{\mathrm{pri}})+\delta$; else $h_0$
\end{algorithmic}
\end{algorithm}

\section{Experiments}
\label{sec:exp}

\begin{table*}[t]
\centering
\small
\setlength{\tabcolsep}{8pt}
\begin{tabular}{l|ccccc|c}
\toprule
Method & MBPP & HumanEval & MATH & GSM8K & HotpotQA & Average \\
\midrule
IO (GPT-4o-mini) & 71.83 & 88.13 & 46.40 & 87.10 & 68.12 & 72.32 \\
\midrule
CoT              & 72.36\up{0.53} & 87.49\dn{0.64} & 46.53\up{0.13} & 86.89\dn{0.21} & 67.88\dn{0.24} & 72.23\dn{0.09} \\
CoT-SC (5-shot)  & 73.60\up{1.77} & 88.60\up{0.47} & 47.91\up{1.51} & 87.57\up{0.47} & 68.87\up{0.75} & 73.31\up{0.99} \\
\midrule
LLM-Debate       & 70.29\dn{1.54} & 88.68\up{0.55} & 48.54\up{2.14} & 89.47\up{2.37} & 70.45\up{2.33} & 73.49\up{1.17} \\
MultiPersona     & 73.19\up{1.36} & 88.32\up{0.19} & 45.43\dn{0.97} & 87.50\up{0.40} & 69.25\up{1.13} & 72.74\up{0.42} \\
MacNet           & 65.28\dn{6.55} & 84.57\dn{3.56} & 45.18\dn{1.22} & 87.95\up{0.85} & 69.75\up{1.63} & 70.55\dn{1.77} \\
\midrule
GPTSwarm         & 77.43\up{5.60} & 89.32\up{1.19} & 47.88\up{1.48} & 89.14\up{2.04} & 69.88\up{1.76} & 74.73\up{2.41} \\
ADAS             & 68.13\dn{3.70} & 84.19\dn{3.94} & 43.18\dn{3.22} & 86.12\dn{0.98} & 64.50\dn{3.62} & 69.22\dn{3.10} \\
AFlow            & 81.67\up{9.84} & 90.93\up{2.80} & 51.28\up{4.88} & 91.16\up{4.06} & \underline{73.50}\up{5.38} & 77.71\up{5.39} \\
MaAS             & 82.17\up{10.34} & \underline{92.85}\up{4.72} & 51.82\up{5.42} & \underline{92.30}\up{5.20} & 70.38\up{2.26} & 77.90\up{5.58} \\
\midrule
ARG-Designer     & 68.91\dn{2.92} & 89.31\up{1.18} & 50.00\up{3.60} & 90.81\up{3.71} & 70.13\up{2.01} & 73.83\up{1.51} \\
FlowSteer        & \underline{85.34}\up{13.51} & 90.84\up{2.71} & \textbf{54.73}\up{8.33} & 88.53\up{1.43} & 70.63\up{2.51} & \underline{78.01}\up{5.69} \\
\midrule
\textbf{MorphFlow}  & \textbf{89.44}\up{17.61} & \textbf{93.89}\up{5.76} & \underline{52.67}\up{6.27} & \textbf{92.70}\up{5.60} & \textbf{74.52}\up{6.40} & \textbf{80.64}\up{8.32} \\
\bottomrule
\end{tabular}
\caption{Main results (\%, means over three independent runs). MorphFlow achieves 80.64\% average, ranking first on four of five benchmarks. Arrows show absolute percentage-point differences relative to the IO baseline. Best and second-best results are in \textbf{bold} and \underline{underlined}.}
\label{tab:main}
\end{table*}

\subsection{Experiment Setup}
\label{sec:setup}

\noindent\textbf{Tasks and Benchmarks.} We evaluate MorphFlow on five public
benchmarks across three domains: (1) mathematical reasoning, GSM8K
\cite{cobbe2021gsm8k} and MATH \cite{hendrycks2021math}; (2) code generation,
MBPP \cite{austin2021mbpp} and HumanEval \cite{chen2021humaneval}; and
(3) multi-hop reading comprehension, HotpotQA \cite{yang2018hotpotqa}. We report
accuracy for GSM8K and MATH, pass@1 for MBPP and HumanEval, and F1 for HotpotQA.
Following established practices in workflow optimization \cite{zhang2024aflow},
we divide each benchmark into training and test sets using a 1:4 ratio for
offline policy learning and evaluation. For code-generation tasks, we expose one benchmark-provided example test per problem as an inference-available execution signal, following AFlow and MaAS. All methods with code-execution capability have access to the same example test, while methods that do not execute code (e.g., IO, CoT) are inherently unable to leverage it, which reflects a difference in method capability rather than data access. All reported quantitative scores are arithmetic means over three independent runs.

\noindent\textbf{Baselines.} We compare MorphFlow with four groups of baselines.
\emph{Single-agent prompting}: IO, CoT \cite{wei2022chain}, and CoT-SC
\cite{wang2022selfconsistency}. \emph{Hand-crafted multi-agent systems}:
LLM-Debate \cite{du2023debate}, MultiPersona \cite{wang2023unleashing}, and
MacNet \cite{qian2024macnet}. \emph{Reusable workflow optimization and
architecture selection}: GPTSwarm \cite{zhuge2024gptswarm}, ADAS
\cite{hu2025automated}, AFlow \cite{zhang2024aflow}, and MaAS
\cite{zhang2025maas}. \emph{Query-adaptive topology orchestration}:
ARG-Designer \cite{li2025argdesigner} and FlowSteer \cite{zhang2026flowsteer}.
The paradigm distinctions among these groups follow the taxonomy of Section~\ref{sec:related}.
Dataset statistics, per-benchmark sampling protocol, and baseline
implementation and reproduction details are provided in Appendix~\ref{sec:supp_repro}.

\noindent\textbf{Implementation Details.} Unless otherwise stated, all methods
use the closed-source \texttt{gpt-4o-mini} \cite{openai2024gpt4omini} as the
execution backbone, accessed via API under the same data
splits and evaluation protocol. To test backbone transfer, MorphFlow is
additionally evaluated with the open-source \texttt{DeepSeek-V3.1}
\cite{deepseekai2024deepseekv3technicalreport} and \texttt{Qwen3-235B-A22B}
\cite{qwen3technicalreport} in Section~\ref{sec:analysis}. MorphFlow uses a
masked Dueling-DQN policy with a cross-attention state encoder (hidden width
$256$, $4$ heads); node semantics and query context use
\texttt{all-MiniLM-L6-v2} embeddings ($D=384$), with graph budget $N_{\max}=10$.
The trainable policy contains $870{,}153$ parameters ($3.48$\,MB in FP32),
excluding the frozen sentence encoder.
We train for $300$ episodes with edit horizon
$T_{\text{off}}=4$, discount
$\gamma=0.99$, and a top-$K$ population ($K=5$) ranked by a population score on
a fixed training subset. For inference, MorphFlow initializes from the population
prior and, when optimization is active, produces one greedy edit rollout by default ($R=1$)
of up to $T_{\text{test}}=4$ edits, executing only finalized candidates. The
rollout itself performs no LLM calls.
Full hyperparameters are in Appendix~\ref{sec:supp_hyper}.

\subsection{Performance Analysis}
\label{sec:perf}

Table~\ref{tab:main} compares MorphFlow against 12 baselines across the five benchmarks.

\noindent\textbf{Obs.\,1: MorphFlow achieves the best average performance and
ranks first on four of five benchmarks.} MorphFlow attains $80.64\%$ average,
surpassing hand-crafted multi-agent systems by $7.15\!\sim\!10.09$ points and
automated workflow-search methods by $2.74\!\sim\!11.42$ points. It improves on the
strongest automated methods FlowSteer ($78.01\%$), MaAS ($77.90\%$), and AFlow
($77.71\%$). Across three independent runs on representative benchmarks spanning all three domains, MorphFlow exhibits low run-to-run variance ($\text{mean}\pm\text{SD}$): $89.44\pm0.29\%$ vs.\ $87.97\pm0.29\%$ (w/o TTO) on MBPP, $52.67\pm0.21\%$ vs.\ $51.03\pm0.21\%$ on MATH, and $74.52\pm0.12\%$ vs.\ $74.05\pm0.12\%$ on HotpotQA; paired bootstrap tests over test instances confirm statistically significant improvements over both w/o TTO and compared baselines ($p<0.01$). The largest gains are
on code generation, consistent with the availability of executable
feedback. On MATH, FlowSteer attains higher accuracy
($54.73\%$ vs.\ our $52.67\%$) using an end-to-end fine-tuned orchestration
policy; MorphFlow ranks second and remains above the comparable automated
methods MaAS ($51.82\%$) and AFlow ($51.28\%$).

\subsection{Cost and Latency Analysis}
\label{sec:cost}

\begin{figure}[t]
\centering
\includegraphics[width=\columnwidth]{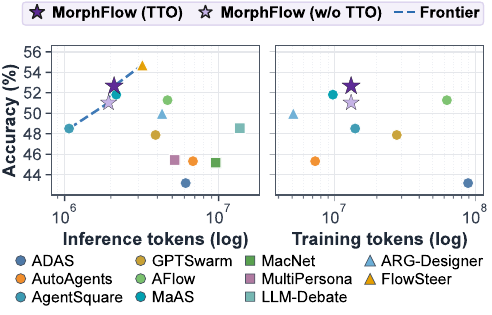}
\caption{Accuracy--cost trade-off on MATH; the dashed line marks the
non-dominated inference frontier.}
\label{fig:pareto}
\end{figure}

\begin{table}[t]
\centering
\small
\setlength{\tabcolsep}{4pt}
\begin{tabular}{lccc}
\toprule
Method & Acc.\ (\%) & Inference & Train \\
\midrule
ADAS         & 43.18 & 6.11  & 88.95 \\
GPTSwarm     & 47.88 & 3.89  & 27.70 \\
LLM-Debate   & 48.54 & 13.73 & --- \\
ARG-Designer & 50.00 & 4.30  & 5.09 \\
AFlow        & 51.28 & 4.66  & 62.88 \\
MaAS         & 51.82 & 2.16  & 9.74 \\
FlowSteer    & \textbf{54.73} & 3.20 & ---$^{\dagger}$ \\
\midrule
\textbf{MorphFlow} & 52.67 & \textbf{2.10} & 13.12 \\
\bottomrule
\end{tabular}
\caption{Accuracy and token cost on MATH (millions). $^{\dagger}$FlowSteer fine-tunes an 8B policy model, whose cost is not directly comparable in tokens.}
\label{tab:cost}
\end{table}

\begin{table}[t]
\centering\small
\begin{tabular}{lcc}
\toprule
Method & MBPP (s/query) & MATH (s/query) \\
\midrule
AFlow & 12.8 & 31.4 \\
FlowSteer & 18.6 & 38.5 \\
\textbf{MorphFlow (Ours)} & \textbf{10.2} & \textbf{26.2} \\
\bottomrule
\end{tabular}
\caption{Mean end-to-end inference latency (seconds per query) under $R=1$. Non-LLM controller rollout and local proxy evaluation account for $<45$\,ms/query.}
\label{tab:latency}
\end{table}

We use MATH as a representative benchmark to examine the accuracy--cost
trade-off, separating one-time offline training cost from recurring inference
cost. Table~\ref{tab:cost} reports token consumption, and
Figure~\ref{fig:pareto} visualizes the trade-off.

\noindent\textbf{Obs.\,2: MorphFlow achieves a favorable accuracy--cost and wall-clock latency trade-off.} For inference, MorphFlow reaches $52.67\%$ accuracy with
$2.10$M tokens, placing it on the non-dominated frontier with FlowSteer.
It uses $2.22\times$ fewer tokens than AFlow
while improving accuracy by $1.39$ points, and achieves $0.85$ points higher
accuracy than MaAS at a comparable cost. FlowSteer is more accurate but consumes
$52\%$ more tokens and fine-tunes an $8$B policy model, whose
offline cost is not represented in the token comparison. MorphFlow uses $13.12$M offline training tokens, substantially fewer than AFlow,
ADAS, and GPTSwarm, although more than MaAS and ARG-Designer. This one-time cost
is amortized across test queries, while its recurring cost remains on the
inference frontier.

Beyond token counts, policy encoding, pre-screen masking, and $T_{\text{test}}$-step graph rollouts manipulate compact in-memory DAG tensors ($3.48$\,MB policy, zero LLM calls) and local proxy evaluation uses only deterministic parsing or local example-test execution, keeping combined non-LLM orchestration overhead below $45$\,ms per query. At $R=1$, TTO adds at most one finalized workflow execution per query, averaging $1.26$ workflow executions/query on MBPP ($26.10\%$ trigger rate) and $2.00$ executions/query on MATH. Consequently, MorphFlow achieves lower end-to-end wall-clock latency per query than both AFlow and FlowSteer on MBPP and MATH under identical API conditions (Table~\ref{tab:latency}).

\subsection{Framework Analysis}
\label{sec:analysis}

\begin{table}[t]
\centering\small
\begin{tabular}{lcccc}
\toprule
& \multicolumn{2}{c}{DQN} & \multicolumn{2}{c}{PPO} \\
\cmidrule(lr){2-3}\cmidrule(lr){4-5}
Task & w/o & TTO & w/o & TTO \\
\midrule
GSM8K     & 92.61 & 92.70 & 90.43 & 73.55 \\
MATH      & 51.03 & 52.67 & 52.47 & 51.23 \\
HumanEval & 93.13 & 93.89 & 90.84 & 92.37 \\
MBPP      & 87.97 & 89.44 & 82.40 & 83.58 \\
HotpotQA  & 74.05 & 74.52 & 72.64 & 74.23 \\
\bottomrule
\end{tabular}
\caption{Effect of TTO under Dueling-DQN and PPO. DQN with TTO improves all five benchmarks; PPO improves only three and degrades sharply on GSM8K.}
\label{tab:tto-opt}
\end{table}

\noindent\textbf{Effect of test-time topology optimization and optimizer flexibility.}
TTO improves all five benchmarks under Dueling-DQN (Table~\ref{tab:tto-opt}),
with the largest gains on MATH ($+1.64$) and MBPP ($+1.47$). The small gain on
GSM8K ($+0.09$) reflects its already high baseline accuracy and limited
remaining headroom. The graph-editing formulation is not restricted to a single RL optimizer:
replacing Dueling-DQN with Proximal Policy Optimization \cite{schulman2017ppo,schulman2016gae} while retaining the encoder, action space,
pre-screen mask, validity mechanism, and reward shows that PPO improves
with TTO on three of five benchmarks but degrades sharply on GSM8K, whereas
DQN improves consistently across all tasks. We therefore default to Dueling-DQN.

\begin{table}[tb]
\centering\footnotesize
\setlength{\tabcolsep}{2.4pt}
\begin{tabular}{lcccc}
\toprule
Variant & \multicolumn{2}{c}{MBPP} & \multicolumn{2}{c}{MATH} \\
\cmidrule(lr){2-3}\cmidrule(lr){4-5}
 & Pass@1 & Tokens & Acc. & Tokens \\
\midrule
w/o Prior ($R=1$) & 85.63 & 568k & 50.21 & 1.74M \\
Prior only (w/o TTO) & 87.97 & 612k & 51.03 & 1.93M \\
Fixed + resamp.\ ($R=1$) & 88.26 & 799k & 52.06 & 1.99M \\
Fixed + resamp.\ ($R=2$) & 88.37 & 984k & 52.26 & 2.05M \\
Random edits ($R=1$) & 88.56 & 851k & 49.59 & 2.16M \\
Heuristic (\texttt{Fork$\to$Merge}) & 88.56 & 815k & 51.85 & 2.24M \\
\textbf{MorphFlow ($R=1$)} & \textbf{89.44} & 730k & \textbf{52.67} & 2.10M \\
\bottomrule
\end{tabular}
\caption{Component, candidate-execution, and heuristic-search controls on MBPP (pass@1, \%) and MATH (accuracy, \%). ``Tokens'' reports total test-set inference tokens.}
\label{tab:matched-budget}
\end{table}

\noindent\textbf{Isolating prior, learned editing, and candidate-execution controls.}
To separate the contributions of the population prior $\mathcal{P}$, learned graph-editing policy $Q_\theta$, and additional test-time candidate executions, Table~\ref{tab:matched-budget} compares seven variants under identical priors, trigger rules, public-test access, proxy scoring, and cautious acceptance rules: (i)~\emph{w/o Prior ($R=1$)} applies $Q_\theta$ directly from the minimal $3$-node single-solver seed (\texttt{Start\,$\to$\,Solver\,$\to$\,End}); (ii)~\emph{Prior only (w/o TTO)} executes $G_{\mathrm{pri}}$ once; (iii)~\emph{Fixed + resampling ($R=1,2$)} decodes $1$ or $2$ additional executions from the unchanged prior $G_{\mathrm{pri}}$ under the same selection rule; (iv)~\emph{Random edits ($R=1$)} samples uniformly from the pre-screened action set $\mathcal{A}_t$; and (v)~\emph{Heuristic (\texttt{Fork$\to$Merge})} deterministically adds a parallel generation branch and verifier/ensemble merge. Even without $\mathcal{P}$, TTO from the minimal seed reaches $85.63\%$ on MBPP and $50.21\%$ on MATH (well above IO at $71.83\%$ and $46.40\%$), while initializing from $\mathcal{P}$ lifts accuracy to $89.44\%$ and $52.67\%$. Crucially, learned graph edits outperform fixed-topology resampling at both $R=1$ ($+1.18$ pts on MBPP while saving $68{,}890$ tokens via non-LLM \textsf{Test}/\textsf{CandidateFallback}, and $+0.61$ pts on MATH) and $R=2$ ($+1.07$ pts on MBPP with $254$k fewer tokens, and $+0.41$ pts on MATH), as well as random masked edits and deterministic \texttt{Fork$\to$Merge} expansion at lower token cost.

\begin{table}[tb]
\centering\footnotesize
\setlength{\tabcolsep}{2.1pt}
\begin{tabular}{@{}lccccccc@{}}
\toprule
Task & Trig. & Acc. & Edits & W$\to$C & C$\to$W & $\Delta$Score & Infeas. \\
 & (\%) & (\%) & /q & & & (pts) & (\%) \\
\midrule
MBPP     & 26.10  & 13.78  & 0.41 & 9  & 4  & $+1.47$ & 0.00 \\
MATH     & 100.00 & 100.00 & 2.00 & 37 & 29 & $+1.64$ & 0.00 \\
HotpotQA & 100.00 & 100.00 & 4.00 & 75 & 12 & $+7.88$ & 0.00 \\
\bottomrule
\end{tabular}
\caption{Outcome-level test-time editing behavior averaged over three runs. Trigger (Trig.) and acceptance (Acc.) rates use all test queries as the denominator; Edits/q denotes mean applied edits per query; infeasibility (Infeas.) is measured over finalized edited-candidate attempts prior to selection. W$\to$C and C$\to$W count prior errors repaired and regressions remaining after selection. HotpotQA uses normalized exact match (EM) here, whereas Table~\ref{tab:main} reports F1.}
\label{tab:behavior}
\end{table}

\noindent\textbf{Outcome-level test-time editing behavior.}
Table~\ref{tab:behavior} summarizes runtime editing diagnostics across MBPP, MATH, and HotpotQA. On MBPP, the code-specific trigger activates TTO on only $26.10\%$ of test queries (those failing compilation, entry-point, or public-example checks), yielding a $+5.62$-point pass@1 gain on the triggered subset ($+1.47$ points overall across $341$ queries) with an average of just $0.41$ applied edits/query. On MATH and HotpotQA (always-on trigger), TTO applies $2.00$ and $4.00$ edits/query, repairing $37$ and $75$ prior errors (with HotpotQA diagnostic $\Delta$Score measured in normalized EM over $800$ queries). Across all three benchmarks, finalized edited-candidate infeasibility is $0.00\%$.

\begin{table}[tb]
\centering\footnotesize
\setlength{\tabcolsep}{3pt}
\begin{tabular}{lcccc}
\toprule
Budget ($T_{\text{test}}, R$) & \multicolumn{2}{c}{MBPP} & \multicolumn{2}{c}{MATH} \\
\cmidrule(lr){2-3}\cmidrule(lr){4-5}
 & Pass@1 & Tokens & Acc. & Tokens \\
\midrule
w/o TTO ($0, 0$) & 87.97 & 612k & 51.03 & 1.93M \\
$T_{\text{test}}=1, R=1$ & 88.27 & 654k & 51.65 & 1.98M \\
$T_{\text{test}}=2, R=1$ & 88.86 & 692k & 52.06 & 2.04M \\
\underline{$T_{\text{test}}=4, R=1$ (Ours)} & \underline{89.44} & 730k & \underline{52.67} & 2.10M \\
$T_{\text{test}}=4, R=2$ & 89.54 & 846k & \textbf{52.88} & 2.26M \\
$T_{\text{test}}=4, R=3$ & \textbf{89.74} & 962k & \textbf{52.88} & 2.43M \\
\bottomrule
\end{tabular}
\caption{Scaling test-time edit horizon $T_{\text{test}}$ and rollout count $R$ on MBPP and MATH. Default setting ($T_{\text{test}}=4, R=1$) is underlined; highest accuracy is in \textbf{bold}.}
\label{tab:tto-scaling}
\end{table}

\begin{table}[tb]
\centering\small
\setlength{\tabcolsep}{3.5pt}
\begin{tabular}{lccc}
\toprule
Variant & MBPP & MATH & HotpotQA \\
\midrule
w/o TTO & 87.97 & 51.03 & 74.05 \\
Parameter-only TTO & 88.27 & 51.44 & \textbf{74.52} \\
Topology-only TTO & 89.15 & 52.26 & 74.05 \\
\textbf{Full MorphFlow} & \textbf{89.44} & \textbf{52.67} & \textbf{74.52} \\
\bottomrule
\end{tabular}
\caption{Action-category ablation separating structural topology edits from parameter updates (MBPP pass@1, MATH accuracy, HotpotQA F1; \%).}
\label{tab:edit-types}
\end{table}

\noindent\textbf{Test-time budget scaling and edit-type disentanglement.}
Even at $R=1$, MorphFlow performs closed-loop \emph{execute--edit--verify--select} optimization guided by runtime proxy $S(G,q,h)$ rather than open-loop graph prediction. Varying $T_{\text{test}}\in\{1,2,4\}$ and stochastic rollouts $R\in\{1,2,3\}$ (Table~\ref{tab:tto-scaling}) shows steady improvement up to $T_{\text{test}}=4$---the horizon needed to assemble a parallel generate--verify--fallback motif (Section~\ref{sec:casestudy})---while $R>1$ yields modest extra gains at higher token cost, motivating $T_{\text{test}}=4, R=1$ as the default operating point. Masking action categories at test time (Table~\ref{tab:edit-types}) confirms that structural topology edits (\textsf{Insert}, \textsf{Fork}, \textsf{Merge}, \textsf{Prune}, \textsf{Replace}) drive the primary gains on code ($+1.18$ of $+1.47$ pts on MBPP) and math ($+1.23$ of $+1.64$ pts on MATH), while \textsf{UpdateParam} synergizes with newly forked branches and captures the $+0.47$ F1 gain on HotpotQA where the compact $3$-node prior suffices under expansion penalty $\beta$.

\begin{figure*}[t]
\centering
\includegraphics[width=0.98\textwidth]{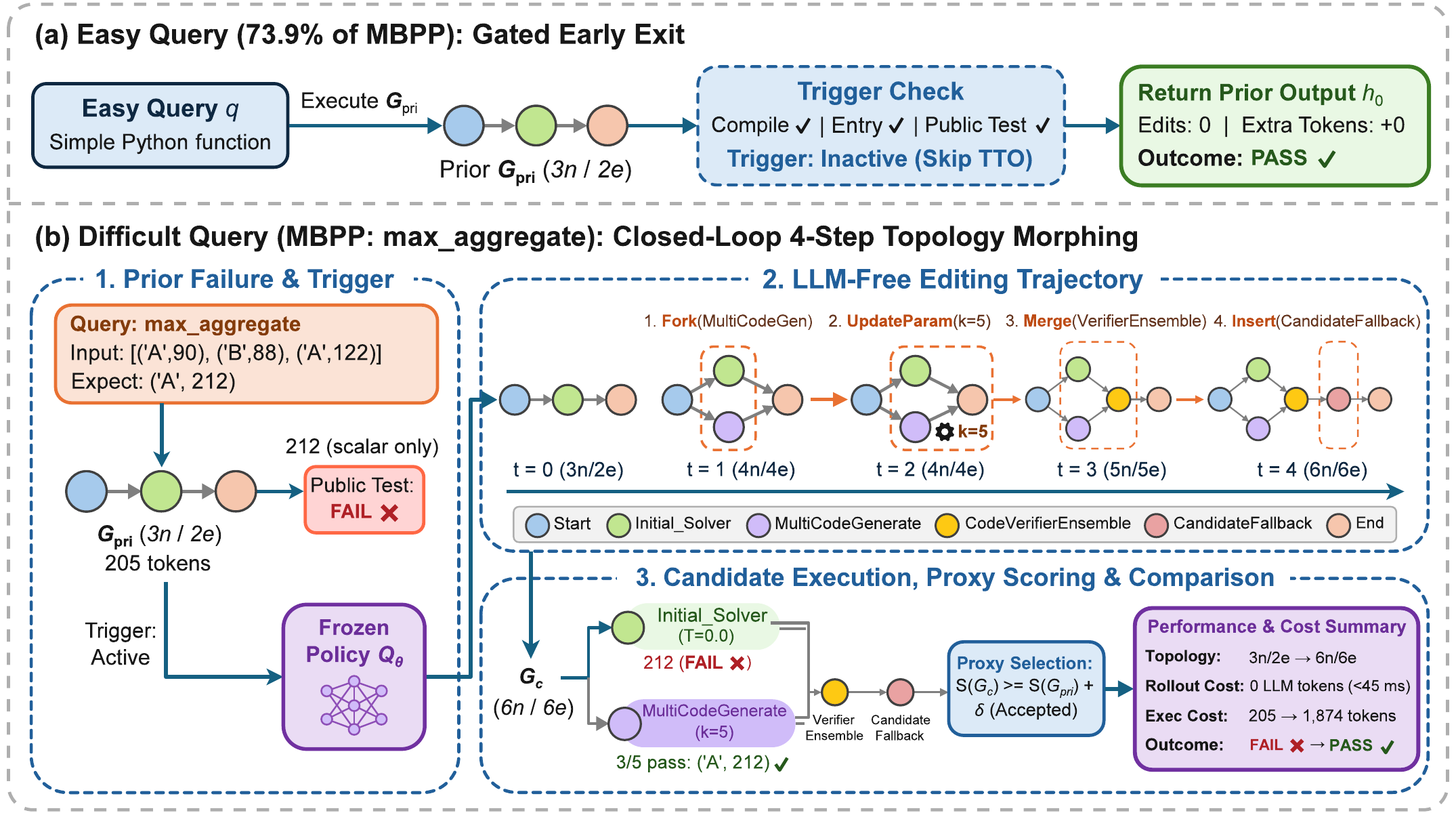}
\caption{Query-adaptive Test-Time Topology Optimization trajectories on MBPP. (a)~Easy queries ($73.9\%$ of MBPP) pass executable checks on the initial $3$-node prior and exit early with zero edits and zero extra tokens. (b)~On the difficult \texttt{max\_aggregate} query, a failed public test triggers four LLM-free policy edits ($<45$\,ms) that morph the $3$-node prior ($205$ tokens, \texttt{FAIL}) into a $6$-node parallel generate--verify--fallback DAG ($1{,}874$ tokens, \texttt{PASS}).}
\label{fig:casestudy}
\end{figure*}

\begin{table}[tb]
\centering\small
\begin{tabular}{llcc}
\toprule
Backbone & Variant & MATH & MBPP \\
\midrule
\multirow{3}{*}{DeepSeek-V3.1}
             & IO      & 73.66 & 76.54 \\
             & w/o TTO & 74.85 & 93.25 \\
             & TTO     & 76.95 & 95.60 \\
\midrule
\multirow{3}{*}{Qwen3-235B-A22B}
             & IO      & 78.19 & 72.73 \\
             & w/o TTO & 78.40 & 96.18 \\
             & TTO     & 79.01 & 95.89 \\
\bottomrule
\end{tabular}
\caption{Backbone transfer with the editing policy and topology prior frozen. MorphFlow outperforms all four IO backbones; TTO improves over w/o TTO in three of four.}
\label{tab:backend}
\end{table}

\begin{table}[tb]
\centering\small
\begin{tabular}{lccc}
\toprule
Method & Errors & Structural-failure & Content \\
\midrule
FlowSteer        & 50 & 5          & 45 \\
\textbf{MorphFlow}  & 36 & \textbf{0} & 36 \\
\bottomrule
\end{tabular}
\caption{Error decomposition on MBPP. Validity-aware editing yields zero structural failures for MorphFlow, versus 5 for FlowSteer; MorphFlow's 36 errors are all content-level.}
\label{tab:validity}
\end{table}

\noindent\textbf{Backbone and cross-dataset transfer.}
Replacing \texttt{gpt-4o-mini} at inference with \texttt{DeepSeek-V3.1} and
\texttt{Qwen3-235B-A22B} while keeping $Q_\theta$ and $\mathcal{P}$ frozen (Table~\ref{tab:backend}) outperforms IO across all four settings, and TTO improves over w/o TTO in three of four cases ($-0.29$ pts on Qwen3 MBPP). Moreover, while transferring across distinct domains (e.g., math to code) requires retraining due to domain-specific typed operators, within a domain the frozen policy and prior transfer zero-shot to unseen datasets, reaching $92.37\%$ on HumanEval (from MBPP) and $92.23\%$ on GSM8K (from MATH), closely tracking in-dataset MorphFlow ($93.89\%$ and $92.70\%$; Appendix~\ref{sec:supp_transfer}).

\noindent\textbf{Structural validity.}
Generative topology construction adds a validation burden, since a
query-dependent topology must be checked for executability before it can run,
whereas MorphFlow prevents infeasible finalized edited candidates from replacing
the prior. On MBPP (Table~\ref{tab:validity}), MorphFlow produces no structural-failure
errors, whereas FlowSteer produces $5$ such errors among
its $50$ total, where generated topologies terminate on structures such as
\texttt{Plan\,$\to$\,Decompose} without reaching an executable
answer-producing operator. Appendix~\ref{sec:supp_safeguards} further verifies that equipping FlowSteer with identical post-hoc safeguards leaves its error count unchanged, confirming that MorphFlow's gains extend beyond validation and fallback alone.

\subsection{Qualitative Trajectory Analysis}
\label{sec:casestudy}

Figure~\ref{fig:casestudy} illustrates how MorphFlow dynamically allocates workflow structure across easy and difficult queries on MBPP. For straightforward queries whose initial $3$-node, $2$-edge prior (Start $\to$ Code\-Generate $\to$ End) passes compilation, entry-point verification, and the public example test on the first call ($73.90\%$ of MBPP test queries; Figure~\ref{fig:casestudy}a), the trigger remains inactive, returning the prior solution immediately with zero graph edits and no extra tokens.

Conversely, on the harder \texttt{max\_aggregate} query---which requires returning the \emph{(name, total)} pair with the maximum aggregated score rather than the scalar maximum alone (Figure~\ref{fig:casestudy}b)---the single-generator prior ($205$ tokens) misreads the specification and returns $212$ instead of \texttt{(\textquotesingle A\textquotesingle, 212)}, failing the public test and activating TTO. Without invoking any LLM during rollout, the frozen policy applies four grounded edits from Table~\ref{tab:action-prims}: (1)~Fork on Initial\_Solver to add a parallel Multi\-Code\-Generate branch ($3$n/$2$e $\to$ $4$n/$4$e), (2)~Update\-Param on Multi\-Code\-Generate (num\_candidates${}=5$) to diversify prompt variants, (3)~Merge via Code\-Verifier\-Ensemble ($4$n/$4$e $\to$ $5$n/$5$e), and (4)~Insert of Candidate\-Fallback ($5$n/$5$e $\to$ $6$n/$6$e). Executing the finalized $6$-node workflow consumes $1{,}874$ tokens, where $3/5$ diversified candidates pass public verification and Candidate\-Fallback forwards a valid tuple-returning implementation (FAIL $\to$ PASS). Complete operator-level code and I/O traces are provided in Appendix~\ref{sec:supp_casestudy}.

\section{Conclusion}
\label{sec:conclusion}

We introduced MorphFlow, a framework for query-adaptive workflow
orchestration through Test-Time Topology Optimization. MorphFlow amortizes
workflow optimization into a compact query-conditioned graph-editing policy and
a reusable population of executable topology priors, then applies bounded,
validity-aware optimization with label-free selection at inference. Across five
benchmarks, it achieves the best average performance and maintains a favorable
accuracy--cost and wall-clock latency trade-off. The frozen controller transfers to alternative
execution backbones and unseen within-domain datasets without retraining, and value-based Dueling-DQN proves more
stable than PPO in this masked editing space. Future work includes extending typed operator interfaces beyond bounded series--parallel DAGs to open-ended multimodal and interactive tool-use environments (Appendix~\ref{sec:supp_extensibility}).

\section*{Acknowledgments}

This work was supported in part by the National Natural Science Foundation of China (NSFC) under Grants U22A2054 and 62572132, in part by the Guangdong Basic and Applied Basic Research Foundation under Grant 2025A1515010137, and in part by the Guangxi Natural Science Foundation of China under Grant 2026GXNSFGB00640004.

\bibliography{aaai2027}

\clearpage
\appendix

\lstdefinestyle{supplement}{%
    basicstyle={\footnotesize\ttfamily\linespread{0.96}\selectfont},
    breaklines=true,
    breakatwhitespace=false,
    columns=fullflexible,
    keepspaces=true,
    showstringspaces=false,
    frame=l,
    framerule=0.35pt,
    framesep=4pt,
    xleftmargin=7pt,
    framexleftmargin=3pt,
    captionpos=b,
    aboveskip=5pt,
    belowskip=5pt,
    abovecaptionskip=3pt,
    belowcaptionskip=0pt,
    tabsize=2}
\lstset{style=supplement}

\section{Hyperparameters and Coefficients}
\label{sec:supp_hyper}

\subsection{Encoder Architecture and Policy Network}

The query-conditioned workflow-graph encoder introduced in Eq.~\eqref{eq:encoder} uses the following architecture. Each operator node $v \in V(G_t)$ is represented by concatenating five feature vectors:
\begin{itemize}
    \item $\phi_{\text{type}}(v)$: one-hot encoding over operator classes (with dedicated slots for \textsf{start}/\textsf{end}; padded rows are all-zero). Dimension: 19. Besides the 15 public library classes of Appendix~\ref{sec:supp_op_cat} and the two terminals, the implementation retains two internal compiler-compatibility/control slots (a generic operator slot and a composite fallback-or-repair slot). These internal slots stabilize checkpoint shape and are not additional grounded atomic operators in the reported action catalogue.
    \item $\phi_{\text{param}}(v)$: fixed-key vector encoding operator configuration (temperature; normalized \texttt{max\_retries}, \texttt{num\_candidates}, \texttt{min\_k}; boolean flags \texttt{code\_rerank}, \texttt{candidate\_fallback}, \texttt{repair\_fallback}, etc.), with $0$ for absent keys. Dimension: 12.
    \item $\phi_{\text{struct}}(v)$: structural features (in-degree, out-degree, normalized topological position). Dimension: 3.
    \item $\phi_{\text{sem}}(v)$: semantic embedding of the operator's textual role description, obtained via a frozen \texttt{all-MiniLM-L6-v2} sentence encoder. Dimension: 384.
    \item $\phi_{\text{adj}}(v)$: adjacency indicator marking outgoing edges over the padded topological order. Dimension: $N_{\max} = 10$.
\end{itemize}
The five blocks give a per-node input width of $19+12+3+384+10 = 428$, which the encoder projects to $d_h = 256$.

The node sequence $N_t \in \mathbb{R}^{N_{\max} \times d_h}$ is ordered topologically (Kahn ordering with ties broken by node-insertion order) and padded to $N_{\max} = 10$. The $N_{\max}-|V(G_t)|$ padded rows are masked in the multi-head cross-attention, so the length-$|V(G_t)|$ sequence of Eq.~\eqref{eq:encoder} and this fixed-width padded form are equivalent for computing $z_t$. The raw query branch concatenates the 384-dimensional frozen query embedding with one zero-valued compatibility channel before projection to $u=\mathrm{Enc}_q(q)$; the channel is fixed at zero at inference and introduces no label or execution signal.

Multi-head cross-attention ($M=4$ heads, head dimension $d_h/M = 64$) lets the query token attend to the node sequence, producing a context-aware representation fused with the query embedding: $z_t = \mathrm{Enc}_f([u; \mathrm{MHA}(u, N_t, N_t)])$. The fused feature $z_t$ ($d_h = 256$) feeds dueling value and advantage heads:
\begin{equation}
\begin{aligned}
V_\theta(z_t) &= \mathrm{MLP}_V(z_t), \\
A_\theta(z_t, a) &= \mathrm{MLP}_A(z_t)_a, \\
Q_\theta(z_t, a) &= V_\theta(z_t) + A_\theta(z_t, a) - \frac{1}{|\mathcal{A}_t|} \sum_{a' \in \mathcal{A}_t} A_\theta(z_t, a'),
\end{aligned}
\end{equation}
where $\mathrm{MLP}_V$ and $\mathrm{MLP}_A$ are two-layer perceptrons of hidden width 256. The head has $10\times52=520$ outputs: 46 fully grounded atomic-edit slots per node plus six checkpoint-compatibility macro slots that are masked in all reported experiments. The complete policy network contains $870{,}153$ trainable parameters ($3.48$\,MB in FP32), excluding the frozen sentence encoder.

\subsection{Offline Training Details}

Each training episode samples a query minibatch $\mathcal{Q} \subset \mathcal{D}_{\text{train}}$ of size $8$ and an anchor query $q_{\text{anc}} \in \mathcal{Q}$, initializes the seed graph $G_0$ by sampling from $\mathcal{P}$ according to Eq.~\eqref{eq:pop-sample}, and applies at most $T_{\text{off}} = 4$ edits.

The policy selects actions via $\epsilon$-greedy over $\mathcal{A}_t$, with $\epsilon$ annealed from $1.0$ to $0.05$ over the first $33\%$ of training episodes. A post-transition check verifies acyclicity, type consistency, node budget $N_{\max}$, and compiler compatibility; a failed edit results in a self-loop transition $(G_t, a_t, -\lambda_{\text{val}}, G_t)$ consuming one horizon step. If an invalid edit occurs at the final horizon step, the episode terminates with $-\lambda_{\text{val}}$ and no terminal execution. Otherwise, only a valid finalized graph is executed on $\mathcal{Q}$ to obtain $R_{\text{term}}$ (Eq.~\eqref{eq:terminal-reward}).

Credit assignment applies Eq.~\eqref{eq:densified-reward} with decay factor $\kappa = 0.95$ before storing transitions in replay buffer $\mathcal{B}$ (capacity 10{,}000). Each gradient update samples 64 transitions and minimizes Huber loss (Eq.~\eqref{eq:ddqn}); up to 20 replay updates run per episode once $\mathcal{B}$ contains a full minibatch. Target network $Q_{\bar{\theta}}$ uses soft-update rate $\tau_{\text{soft}} = 0.05$. We use Adam with learning rate $10^{-4}$, max-norm gradient clipping at $1.0$, and $300$ episodes per benchmark.

\subsection{Reward Coefficients and Population Maintenance}

The terminal reward coefficients in Eq.~\eqref{eq:terminal-reward} and Eq.~\eqref{eq:reward} are:
\begin{itemize}
    \item $\lambda_{\text{imp}} = 0.5$: improvement bonus weight.
    \item $\lambda_{\text{rel}} = 1.0$, $\eta_{\min} = 0.5$: reliability penalty weight and threshold (fraction of queries that compile, execute, and parse without runtime error; failing a correctness test alone does not reduce $\eta$).
    \item $\lambda_{\text{bill}} = 0.25$: billed execution-cost coefficient over $\mathcal{Q}$.
    \item $\lambda_V = 0.015$, $\lambda_E = 0.005$, $N_0 = 5$, $E_0 = 5$: node and edge complexity weights and unpenalized size thresholds (including \textsf{start} and \textsf{end}).
    \item $\lambda_{\text{val}} = 1.0$: per-step invalid-edit penalty.
\end{itemize}

Population $\mathcal{P}$ retains the top-$K = 5$ executable workflows ranked on a fixed subset $\mathcal{Q}_{\text{pop}}$ (up to 50 training queries), requiring $U(G_*; \mathcal{Q}_{\text{pop}}) \ge U(G_0; \mathcal{Q}_{\text{pop}})$. Sampling in Eq.~\eqref{eq:pop-sample} uses $\alpha = 2.0$ and $\rho = 0.1$.

\subsection{Test-Time Proxy Score and Difficulty Estimate}

The candidate score in Eq.~\eqref{eq:tto-score} uses $\lambda_{\text{tok}} = 0.002$, $\lambda_d = 8$, and $\beta = 2$. On code generation tasks with public example tests, cautious prior replacement uses margin $\delta = 1.0$; on open-ended mathematical reasoning and reading comprehension tasks without executable test oracles ($\delta = 0$, always-on trigger), $S(G,q,h)$ ranks the feasible edited candidates $\mathcal{H}_F$ and selects $(G^{\mathrm{c}},h^{\mathrm{c}})\in\mathcal{H}_F$ whenever $\mathcal{H}_F\neq\emptyset$ (falling back to $h_0$ otherwise). For every finalized candidate, the runtime records \texttt{compile\_success} ($I_{\mathrm{comp}}$), \texttt{entry\_defined} ($e_{\mathrm{entry}}$), \texttt{execution\_success} ($I_{\mathrm{exec}}$), structural validity ($I_{\mathrm{graph}}$), and public-test pass rate $p_{\mathrm{ex}}\in[0,1]$. A candidate is marked \texttt{feasible} when $I_{\mathrm{graph}}=I_{\mathrm{comp}}=e_{\mathrm{entry}}=I_{\mathrm{exec}}=1$ and output parsing succeeds (excluding public-test correctness from feasibility). Task-specific proxies $\hat{U}(G,q,h)$ are:
\begin{itemize}
    \item \textbf{Code generation (MBPP, HumanEval):}
    \begin{equation}
    \begin{aligned}
    \hat U_{\mathrm{code}}={}&5I_{\mathrm{comp}}+5I_{\mathrm{exec}}+2I_{\mathrm{graph}}\\
    &+15p_{\mathrm{ex}}+5e_{\mathrm{entry}}(1-p_{\mathrm{ex}}).
    \end{aligned}
    \end{equation}
    \item \textbf{Mathematical reasoning (GSM8K, MATH):} Over answer samples $\mathcal{H}(G,q)=\{h_i\}_{i=1}^{m}$ already produced inside $G$ with normalized answers $\nu(h_i)$,
    \begin{equation}
    \operatorname{SC}(\mathcal{H})=
    \frac{1}{m}\max_y\sum_{i=1}^{m}\mathbf{1}[\nu(h_i)=y],
    \end{equation}
    and $\hat U_{\mathrm{math}}=15\operatorname{SC}(\mathcal{H})+2I_{\mathrm{nonempty}}$ (no extra LLM calls).
    \item \textbf{Reading comprehension (HotpotQA):} $\hat U_{\mathrm{read}}=15I_{\mathrm{span}}+2I_{\mathrm{nonempty}}$, where $I_{\mathrm{span}}$ indicates extraction of a well-formed answer span.
\end{itemize}

The label-free query difficulty estimate in Eq.~\eqref{eq:tto-score} is
\begin{equation}
\hat{d}(q) = \min\!\left(1,\ \frac{|q|_{\text{tok}}}{L_0}\right),
\end{equation}
where $|q|_{\text{tok}}$ counts word tokens under \texttt{\textbackslash w+} and $L_0=140$.

\subsection{PPO Variant}

The PPO baseline \cite{schulman2017ppo,schulman2016gae} shares the encoder, action space, pre-screen mask, validity mechanism, and reward, using clip ratio $0.2$, entropy coefficient $0.01$, value coefficient $0.5$, GAE $\lambda = 0.95$, $4$ epochs per episode, and minibatch size $32$.

\section{Operator Library and Interfaces}
\label{sec:supp_operators}

\subsection{Operator Catalogue}
\label{sec:supp_op_cat}

The operator library $\mathcal{O}$ contains 14 core typed operators plus the auxiliary \textsf{Format} operator, grouped into seven functional categories:
\begin{itemize}
    \item \textbf{Direct Generation:} \textsf{AnswerGenerate}, \textsf{CodeGenerate}.
    \item \textbf{Diverse Generation:} \textsf{MultiCodeGenerate}, \textsf{CodeGenerateVariant}.
    \item \textbf{Aggregation / Selection:} \textsf{ScEnsemble}, \textsf{MdEnsemble}, \textsf{CodeVerifierEnsemble}.
    \item \textbf{Verification:} \textsf{Test}, \textsf{Programmer}.
    \item \textbf{Reflection / Review:} \textsf{Review}.
    \item \textbf{Repair / Fallback:} \textsf{Revise}, \textsf{CodeRepair}, \textsf{TestRepairFallback}, \textsf{CandidateFallback}.
    \item \textbf{Auxiliary:} \textsf{Format}.
\end{itemize}

\subsection{Type Interface Signatures}
\label{sec:supp_op_types}

Let $q$ denote the query, $a$ an answer, $c$ a code solution, $\mathcal{C}=\{c_i\}$ a candidate set, $\mathcal T_{\mathrm{pub}}$ public tests, $e$ the required entry-point descriptor, $\ell$ auxiliary analysis text, and $f$ execution or review feedback. Code verification emits a compiler-level bundle
\begin{equation}
\mathsf{CodeBundle}=(c^{*},\mathcal{C},f),
\end{equation}
retaining candidate and verification metadata for downstream fallback while returning a single final code solution. The typed signatures are:
\begin{itemize}
    \item \textsf{AnswerGenerate}: $q \mapsto a$
    \item \textsf{CodeGenerate}: $(q, e) \mapsto c$
    \item \textsf{CodeGenerateVariant}: $(q, e) \mapsto c$ (parameterized by \texttt{variant\_id})
    \item \textsf{MultiCodeGenerate}: $(q, e) \mapsto \mathcal{C}$
    \item \textsf{ScEnsemble}: $(q, \{a_i\}) \mapsto a$
    \item \textsf{MdEnsemble}: $(q, \{a_i\}) \mapsto a$
    \item \textsf{CodeVerifierEnsemble}: $(q, \mathcal{C}, \mathcal T_{\mathrm{pub}}, e) \mapsto \mathsf{CodeBundle}$
    \item \textsf{Test}: $(c, \mathcal T_{\mathrm{pub}}) \mapsto f$
    \item \textsf{Programmer}: $(q, \ell, f) \mapsto a$
    \item \textsf{Review}: $(q, a) \mapsto (\text{verdict}, f)$
    \item \textsf{Revise}: $(q, a, f) \mapsto a'$
    \item \textsf{CodeRepair}: $(q, c, f) \mapsto c'$
    \item \textsf{TestRepairFallback}: $(q, c, \mathcal T_{\mathrm{pub}}, e) \mapsto c_{\mathrm{out}}$
    \item \textsf{CandidateFallback}: $(q, \mathsf{CodeBundle}, \mathcal T_{\mathrm{pub}}, e) \mapsto c_{\mathrm{out}}$
    \item \textsf{Format}: $(q, a) \mapsto a$
\end{itemize}

\textsf{CodeVerifierEnsemble} ranks candidates via deterministic syntax, entry-point, and public-test checks (falling back to semantic LLM ranking only when needed). \textsf{CandidateFallback} is a non-LLM operator that verifies $c^{*}$ and substitutes a passing alternative from $\mathcal{C}$ if $c^{*}$ fails. \textsf{TestRepairFallback} executes $\mathcal T_{\mathrm{pub}}$ and invokes \textsf{CodeRepair} on failure, retaining $c$ if repair does not improve the result.

\subsection{Prompt Templates}

\paragraph{Direct Generation.}
\textbf{AnswerGenerate} ($q \mapsto a$):
\begin{lstlisting}
Think step by step and solve the problem.
1. In the "thought" field, explain your thinking
   process in detail.
2. In the "answer" field, provide the final
   answer concisely and clearly. The answer
   should be a direct response to the question,
   without including explanations or reasoning.
Your task: {input}
\end{lstlisting}

\textbf{CodeGenerate} ($(q, \text{entry\_point}) \mapsto c$):
\begin{lstlisting}
You are solving a Python programming task.

Required entry point: `{entry_point}`

Write a complete Python solution that defines
the required function exactly. Follow these
rules:
1. Preserve the required function name, parameter
   names, and parameter count implied by the
   prompt.
2. Do not read from stdin, print output, include
   a main block, or include test code.
3. You may define helper functions or import
   standard-library modules when useful.
4. Use the examples, assertions, docstring, and
   function signature in the prompt to infer
   edge cases.
5. Do not hard-code the visible examples;
   implement the general algorithm.
6. Return only valid Python code.

Additional guidance (if any): {instruction}

Problem: {problem}
\end{lstlisting}

\paragraph{Diverse Generation.}
\textbf{MultiCodeGenerate} fills \texttt{\{instruction\}} with diversifying guidance:
\begin{lstlisting}
- Write a concise, general solution. Preserve
  the exact required function signature.
- Write an alternative implementation. Pay
  special attention to edge cases.
- Write a robust implementation using the
  examples only as clues, not as hard-coded
  cases.
- Write the simplest correct implementation.
  Avoid input(), print(), test code, and main
  blocks.
- Write a defensive implementation that handles
  empty inputs and boundary values when
  appropriate.
\end{lstlisting}

\paragraph{Aggregation / Selection.}
\textbf{ScEnsemble} ($(q, \{a_i\}) \mapsto a$):
\begin{lstlisting}
Given the question described as follows:
{question}
Several solutions have been generated to address
the given question. They are as follows:
{solutions}

Carefully evaluate these solutions and identify
the answer that appears most frequently across
them. This consistency in answers is crucial
for determining the most reliable solution.

In the "thought" field, provide a detailed
explanation of your thought process. In the
"solution_letter" field, output only the single
letter ID (A, B, C, etc.) corresponding to the
most consistent solution.
\end{lstlisting}

\textbf{MdEnsemble} ($(q, \{a_i\}) \mapsto a$):
\begin{lstlisting}
Given the question described as follows:
{question}
Several solutions have been generated to address
the given question. They are as follows:
{solutions}

Carefully evaluate these solutions and identify
the solution most capable of solving the problem
among the candidates.

In the "thought" field, provide a detailed
explanation of your thought process. In the
"solution_letter" field, output only the single
letter ID (A, B, C, etc.) corresponding to the
solution.
\end{lstlisting}

\textbf{CodeVerifierEnsemble} ($(q, \mathcal{C}, \mathcal T_{\mathrm{pub}}, e) \mapsto \mathsf{CodeBundle}$):
\begin{lstlisting}
You are selecting the best Python solution for
a coding benchmark.

Required entry point: `{entry_point}`

Problem: {question}

Candidate solutions: {solutions}

Choose the candidate most likely to be correct
on the required functionality. Prefer a
candidate that:
1. Defines the required entry point exactly.
2. Preserves the function signature implied by
   the prompt.
3. Returns values instead of reading stdin or
   printing output.
4. Is complete, executable Python code without
   tests or a main block.
5. Implements the general algorithm rather than
   hard-coding examples.
6. Handles edge cases suggested by examples,
   assertions, constraints, or docstrings.

In the "thought" field, briefly explain why
the chosen candidate is most reliable. In the
"solution_letter" field, output only the single
letter ID (A, B, C, etc.) corresponding to the
best candidate.
\end{lstlisting}

\paragraph{Verification.}
\textbf{Test} executes code locally against public tests without LLM calls. \textbf{Programmer} ($(q, \ell, f) \mapsto a$):
\begin{lstlisting}
You are a professional Python programmer. Your
task is to write complete, self-contained code
based on a given problem and output the answer.

Problem description: {problem}
Other analysis: {analysis}
{feedback}

Your code should:
1. Implement the calculation steps described in
   the problem.
2. Define a function named `solve` that performs
   the calculation and returns the result,
   obtaining all necessary inputs from within
   the function.
3. Return the final calculation result from `solve`.

Ensure the code is efficient, well-commented,
and follows best practices. The output should
be limited to basic data types (strings,
integers, floats).
\end{lstlisting}

\paragraph{Reflection / Review.}
\textbf{Review} ($(q, a) \mapsto (\text{verdict}, f)$):
\begin{lstlisting}
Given a problem and a thoughtful solution, your
task is to use critical thinking to review the
solution's correctness and provide a review
result in boolean format.

problem: {problem}
solution: {solution}

If you are highly confident that the final
answer is incorrect, return False and give
feedback for the error. Otherwise, return True
and give an explanation for the correctness.
\end{lstlisting}

\paragraph{Repair / Fallback.}
\textbf{Revise} ($(q, a, f) \mapsto a'$):
\begin{lstlisting}
Given a problem and a thoughtful solution that
was just reviewed as incorrect, your task is to
revise the solution to solve the problem correctly.

problem: {problem}
solution: {solution}
feedback: {feedback}

Ensure the output is self-contained, without
any additional text or test cases.
\end{lstlisting}

\textbf{CodeRepair} ($(q, c, f) \mapsto c'$):
\begin{lstlisting}
Given a code problem and a Python solution that
failed to pass tests or execute, analyze the
reason for the failure and propose a better
solution.

### problem
{problem}

### Code Solution
{solution}

### Execution Result
{exec_pass}

#### Failed Test Case
{test_fail}

Provide a reflection on the failure, followed
by a better code solution without any
additional text or test cases.
\end{lstlisting}

Re-implementation repair template when exact function re-emission is required:
\begin{lstlisting}
You are a professional Python programmer.
Implement the required function for a coding
benchmark.

Required entry point: `{entry_point}`

Problem description: {problem}

Feedback from previous attempt, if any:
{feedback}

Requirements:
1. Define the function `{entry_point}` exactly
   as required.
2. Preserve the function signature implied by
   the prompt.
3. Do not read from stdin, print output, add a
   main block, or include tests.
4. Return the correct value from the function.
5. Handle edge cases suggested by examples,
   assertions, constraints, or docstrings.
6. Avoid hard-coding visible examples; implement
   the general algorithm.
7. Return only complete, runnable Python code.
\end{lstlisting}

\paragraph{Auxiliary.}
\textbf{Format} ($(q, a) \mapsto a$):
\begin{lstlisting}
For the question described as
{problem_description}, extract a short and
concise answer containing only one word or a
few words from the following solution:
{solution}. Make sure there are no additional
comments or explanations in your response.
\end{lstlisting}

\subsection{Grounded Action Space and Index Scheme}
\label{sec:supp_action_space}

The grounded primitive set $\mathcal{A}_{\mathrm{prim}}$ enumerates 46 realizations of \textsf{Insert}, \textsf{Fork}, \textsf{Merge}, \textsf{Prune}, \textsf{Replace}, \textsf{UpdateParam}, and \textsf{Stop} (with $P=52$ physical positions including six always-masked checkpoint-compatibility slots). Over the padded topological node sequence ($N_{\max}=10$), flat action index $a$ decodes as
\begin{equation}
\text{node\_idx} = \left\lfloor a / P \right\rfloor, \qquad
\text{prim\_idx} = a \bmod P.
\end{equation}
\textsf{Stop} is active only at the \textsf{start}-node slot, and padded node slots are always masked. Table~\ref{tab:action-prims} summarizes the grounded edit realizations.

\begin{table}[tb]
\centering
\setlength{\tabcolsep}{3pt}
\footnotesize
\begin{tabular}{@{}p{1.75cm}p{6.25cm}@{}}
\toprule
Edit & Grounded choices and local effect \\
\midrule
Insert & Add a grounded operator after the target: AnswerGenerate, CodeGenerate, MultiCodeGenerate, CodeGenerateVariant, CodeVerifierEnsemble, ScEnsemble, Test, TestRepairFallback, CandidateFallback, CodeRepair, or Programmer. \\
Fork & Add a compatible sibling branch using AnswerGenerate, CodeGenerate, MultiCodeGenerate, CodeGenerateVariant, or Programmer. \\
Merge & Join compatible branches using ScEnsemble or CodeVerifierEnsemble. \\
Prune & Remove the target operator and reconnect its predecessors and successors. \\
Replace & Replace the target class with MultiCodeGenerate or CodeGenerate. \\
UpdateParam & Update one typed attribute: temperature $\in\{0.0,0.7\}$; max\_retries $\in\{1,5\}$; min\_k $\in\{3,7\}$; num\_candidates $\in\{3,5\}$; instruction\_id $\in\{0..3\}$; variant\_id $\in\{0..4\}$; code\_rerank, candidate\_fallback, or repair\_fallback set to true; repair\_on\_exec\_only or use\_code\_output set to true/false. \\
\textsf{Stop} & Finalize the current graph. \\
\bottomrule
\end{tabular}
\caption{Grounded realizations of the atomic edit library used in our experiments. Every realization is paired with a target node and remains subject to the type and feasibility mask.}
\label{tab:action-prims}
\end{table}

Mathematical reasoning exposes \textsf{AnswerGenerate}, \textsf{ScEnsemble}, and \textsf{Programmer}; reading comprehension exposes answer generation and aggregation; code generation exposes the typed code operators of Section~\ref{sec:supp_op_types}. Library operators \textsf{MdEnsemble}, \textsf{Review}--\textsf{Revise}, and \textsf{Format} reserve vocabulary slots for extensibility without altering encoder dimensions.

\section{Reachability and Feasibility}
\label{sec:supp_reachability}

\subsection{Valid Graphs and Grounded Reachability}

Let $\Omega_{\mathrm{valid}}$ denote compiler-supported workflow graphs satisfying designated start/end nodes, acyclicity, $|V|\le N_{\max}$, typed interface compatibility, an output-producing path from start to end, and series--parallel structure. For graph $G$ and query $q$, define
\begin{equation}
\mathcal A_{\mathrm{valid}}(G,q)
=\{a\in\mathcal A_{\mathrm{flat}}:T(G,a)\in\Omega_{\mathrm{valid}}\},
\end{equation}
and starting from executable seed $G_0$ ($\mathcal R_0=\{G_0\}$),
\begin{equation}
\mathcal R_{k+1}=\mathcal R_k\cup
\{T(G,a):G\in\mathcal R_k,\ a\in\mathcal A_{\mathrm{valid}}(G,q)\},
\end{equation}
giving reachable class $\Omega_{\mathrm{reach}}=\bigcup_{k\geq0}\mathcal R_k$.

\paragraph{Proposition 1 (offline validity closure).} Every graph accepted by the offline post-transition validator lies in $\Omega_{\mathrm{valid}}$; hence any finite sequence of accepted training edits starting from $G_0$ remains in $\Omega_{\mathrm{reach}}\subseteq\Omega_{\mathrm{valid}}$.

\emph{Justification.} $G_0\in\Omega_{\mathrm{valid}}$, and at step $t$ an invalid edit produces the self-loop $G_{t+1}=G_t$; closure follows by induction. Restricting adaptation to typed series--parallel DAGs ($N_{\max}=10$) excludes cyclic loops or untyped cross-branch edges in exchange for fast screening and guaranteed compilability, while still expressing sequential chaining, parallel branching, verification-guided selection, and fallback from the minimal $3$-node seed.

\subsection{Three-Layer Feasibility and Safe Selection}
\label{sec:supp_feasibility}

MorphFlow enforces executability across three stages:
\begin{enumerate}
    \item \textbf{Approximate pre-screen ($\mathcal{A}_t$):} filters local operand-signature, producer--consumer type, and node-budget violations without materializing candidate graphs.
    \item \textbf{Offline post-transition validation:} verifies full acyclicity, typed interfaces, reachability, budget, and compiler compatibility during training, penalizing invalid edits via self-loops ($-\lambda_{\mathrm{val}}$).
    \item \textbf{Test-time final validation:} checks structural validity, compilation, safe execution, and output parsing ($F(G,q,h)=1$) on finalized rollout graphs, forming feasible candidate set
    \begin{equation}
    \mathcal H_F=\{(G,h):F(G,q,h)=1\}.
    \end{equation}
\end{enumerate}

\paragraph{Proposition 2 (safe final selection).} No infeasible edited candidate can replace $G_{\mathrm{pri}}$; moreover, if either $G_{\mathrm{pri}}$ is feasible or $\mathcal H_F\neq\emptyset$, the selected workflow is feasible.

\emph{Justification.} By Algorithm~\ref{alg:tto}, $G_{\mathrm{pri}}$ is only ever replaced by a feasible candidate in $\mathcal H_F$ (subject to margin $\delta$ when cautious prior gating is active), and $\mathcal H_F=\emptyset$ returns $h_0$.

\section{Dataset, Reproduction, and Extended Ablations}
\label{sec:supp_repro}

\subsection{Dataset Statistics and Sampling Protocol}

Table~\ref{tab:datasets-supp} summarizes the benchmark problem pools, each partitioned once into disjoint policy-training and held-out test subsets at a 1:4 ratio. GSM8K uses the standard 1{,}319-problem test split; HumanEval uses all 164 problems; MBPP uses all 427 sanitized problems; HotpotQA uses a fixed 1{,}000-question validation sample; and MATH uses 605 level-5 problems across four subareas following MetaGPT. Population-ranking batch $\mathcal{Q}_{\text{pop}}$ contains up to 50 training-partition queries (all 33 for HumanEval). Held-out labels are never accessed for population ranking, hyperparameter tuning, prompt design, or test-time selection.

\begin{table}[tb]
\centering\small
\begin{tabular}{llccc}
\toprule
Domain & Dataset & \#Train & \#Test & Metric \\
\midrule
\multirow{2}{*}{Code}
  & HumanEval & 33 & 131 & pass@1 \\
  & MBPP & 86 & 341 & pass@1 \\
\midrule
\multirow{2}{*}{Math}
  & GSM8K & 264 & 1055 & Accuracy \\
  & MATH & 119 & 486 & Accuracy \\
\midrule
Reading
  & HotpotQA & 200 & 800 & F1 \\
\bottomrule
\end{tabular}
\caption{Problem-pool statistics under the fixed 1:4 policy-training / held-out evaluation split.}
\label{tab:datasets-supp}
\end{table}

\subsection{Token Cost Accounting Protocol}

Offline token totals include all finalized-workflow executions on episode minibatches $\mathcal{Q}$ and population-ranking batches $\mathcal{Q}_{\text{pop}}$ (invalid terminal edits skip workflow execution). Inference token totals include one prior execution per query plus up to $R$ finalized-candidate evaluations on triggered queries; during candidate evaluation on a given query, unchanged deterministic upstream operators from $G_{\mathrm{pri}}$ reuse cached execution outputs rather than re-invoking the LLM, so only newly added, stochastic, or downstream-affected operators incur incremental token cost. Deterministic validation, compilation, parsing, local public-test execution, and policy rollouts invoke zero LLM tokens.

\subsection{Baseline Implementation Details}

All baselines share the fixed data splits, \texttt{gpt-4o-mini} task-execution backbone, public example-test protocol on code benchmarks, and task evaluators:
\begin{itemize}
    \item \textbf{IO, CoT, CoT-SC:} Direct prompting, chain-of-thought, and 5-sample majority-vote self-consistency.
    \item \textbf{LLM-Debate, MultiPersona, MacNet:} 5-agent 2-round debate; multi-persona independent solving plus joint discussion and voting; and fully connected \texttt{MacNet-MESH}.
    \item \textbf{GPTSwarm, ADAS, AFlow:} Official configurations of \citet{zhuge2024gptswarm} and \citet{hu2025automated}, and 20-iteration MCTS workflow search for AFlow.
    \item \textbf{MaAS:} Official four-layer agentic supernet with MiniLM operator embeddings and task-specific operator pools.
    \item \textbf{ARG-Designer:} Official three-stage pipeline (10-iteration cold-start batch size $4$, $80$-epoch autoregressive DAG generator training with 256-d Transformer states, and \textsc{FinalRefer}/\textsc{FinalWriteCode} evaluation).
    \item \textbf{FlowSteer:} Released \texttt{FlowSteer-8b} (Qwen3-8B Flow-Director) paired with \texttt{gpt-4o-mini} executor over 8 progressive canvas-editing rounds.
\end{itemize}

\subsection{Within-Domain Zero-Shot Dataset Transfer}
\label{sec:supp_transfer}

While distinct task domains (e.g., math vs.\ code) use distinct typed operator signatures and require separate offline training, benchmarks within the same domain share the typed operator vocabulary, encoder representation, and selection proxy. Table~\ref{tab:domain-transfer} evaluates zero-shot transfer of the frozen policy $Q_\theta$ and population prior $\mathcal{P}$ trained on MBPP directly to HumanEval, and from MATH directly to GSM8K, without retraining. Zero-shot MorphFlow closely tracks in-dataset MorphFlow and outperforms in-dataset AFlow on both benchmarks.

\begin{table}[tb]
\centering\small
\setlength{\tabcolsep}{5pt}
\begin{tabular}{lcc}
\toprule
Method / Setting & HumanEval & GSM8K \\
\midrule
IO (in-dataset) & 88.13 & 87.10 \\
AFlow (in-dataset) & 90.93 & 91.16 \\
MorphFlow (zero-shot)$^{\ddagger}$ & 92.37 & 92.23 \\
\textbf{MorphFlow (in-dataset)} & \textbf{93.89} & \textbf{92.70} \\
\bottomrule
\end{tabular}
\caption{Within-domain zero-shot dataset transfer (\texttt{gpt-4o-mini} backbone, \%) with $Q_\theta$ and $\mathcal{P}$ frozen from the source dataset ($^{\ddagger}$MBPP$\to$HumanEval and MATH$\to$GSM8K).}
\label{tab:domain-transfer}
\end{table}

\subsection{Structural-Failure Taxonomy and Safeguard Isolation}
\label{sec:supp_safeguards}

In Table~\ref{tab:validity} of Section~\ref{sec:analysis}, each incorrect MBPP prediction is classified into: (1)~\textbf{Structural failure}, where the selected workflow violates the task-output contract or fails graph validation, code loading, entry-point definition, runtime execution, or output parsing; or (2)~\textbf{Content error}, where an executable workflow defines the required entry point and runs without runtime failure, but fails held-out correctness assertions.

To verify that MorphFlow's advantage over FlowSteer stems from learned editing over an executable prior rather than post-hoc validation alone, Table~\ref{tab:safeguards} applies MorphFlow's exact structural, compilation, entry-point, and runtime checks to FlowSteer (\textbf{FlowSteer + Safeguards}) and compares against \textbf{Random edits ($R=1$)}. Adding our safeguards to FlowSteer leaves its error breakdown unchanged ($5$ structural, $45$ content; $85.34\%$), because FlowSteer generates a single progressive canvas trajectory without an executable prior workflow to fall back to when generation terminates on a non-answer-producing topology. Random masked edits eliminate structural failures via $\mathcal{P}$ and safe selection ($88.56\%$), while learned MorphFlow edits further reduce content errors to $36$ ($89.44\%$).

\begin{table}[tb]
\centering\footnotesize
\setlength{\tabcolsep}{3pt}
\begin{tabular}{lcccc}
\toprule
Method & Errors & Struct. & Content & Pass@1 \\
\midrule
FlowSteer & 50 & 5 & 45 & 85.34 \\
FlowSteer + Safeguards & 50 & 5 & 45 & 85.34 \\
Random edits ($R=1$) & 39 & \textbf{0} & 39 & 88.56 \\
\textbf{MorphFlow ($R=1$)} & \textbf{36} & \textbf{0} & \textbf{36} & \textbf{89.44} \\
\bottomrule
\end{tabular}
\caption{MBPP error decomposition and pass@1 (\%) under identical validation and fallback safeguards (means over three runs across $341$ test queries).}
\label{tab:safeguards}
\end{table}

\subsection{Query Conditioning and Minibatch Reward Design}
\label{sec:supp_query_reward}

During offline training, $Q_\theta$ is conditioned on a single anchor query $q_{\mathrm{anc}}\in\mathcal{Q}$ to match single-query inference, while terminal utility $U(G_*;\mathcal{Q})$ and reliability $\eta(G_*)$ in Eq.~\eqref{eq:terminal-reward} are evaluated over an $8$-query minibatch $\mathcal{Q}$ to avoid the high variance of binary single-query utility in $\{0,1\}$ on the improvement bonus and reliability penalty. Table~\ref{tab:query-reward} shows that zeroing out or shuffling query embeddings degrades performance by $0.88$--$1.17$ pts on MBPP and $1.02$--$1.44$ pts on MATH, confirming genuine instance-specific conditioning, while minibatch reward evaluation outperforms both anchor-only and hybrid rewards.

\begin{table}[tb]
\centering\small
\setlength{\tabcolsep}{4pt}
\begin{tabular}{lcc}
\toprule
Variant & MBPP & MATH \\
\midrule
Query-independent policy & 88.56 & 51.65 \\
Shuffled-query policy & 88.27 & 51.23 \\
\midrule
Anchor-only reward ($q_{\mathrm{anc}}$) & 88.47 & 51.44 \\
Hybrid reward ($0.5\,q_{\mathrm{anc}} + 0.5\,\mathcal{Q}$) & 89.15 & 52.26 \\
\midrule
\textbf{MorphFlow ($q_{\mathrm{anc}}$ + minibatch $\mathcal{Q}$)} & \textbf{89.44} & \textbf{52.67} \\
\bottomrule
\end{tabular}
\caption{Ablations on query conditioning and offline reward granularity on MBPP and MATH (\%, means over three runs).}
\label{tab:query-reward}
\end{table}

\section{Operator-Level Code Trace for Case Study}
\label{sec:supp_casestudy}

Complementing the trajectory visualization in Figure~\ref{fig:casestudy}b (Section~\ref{sec:casestudy}), we provide the complete operator-level code and I/O trace for the MBPP query \texttt{max\_aggregate(stdata)} executed with \texttt{gpt-4o-mini-2024-07-18}:

\begin{lstlisting}[caption={Case-study query and expected output.}]
Query (entry point: max_aggregate)
  input : [('A',90),('B',88),('A',122)]
  expect: ('A', 212)  # (name, total) pair
\end{lstlisting}

\paragraph{Initial workflow ($205$ tokens, \texttt{FAIL}).} The top-ranked population prior executes a single \textsf{CodeGenerate} operator connected directly to the sink:
\begin{lstlisting}[caption={Initial workflow: population prior before TTO.}]
Start -> Initial_Solver -> End  (3n, 2e)
Initial_Solver (CodeGenerate, temp=0.0)
\end{lstlisting}
The single generator returns the scalar maximum value rather than the \texttt{(name, total)} tuple, failing the public example test and activating the TTO trigger:
\begin{lstlisting}[caption={Initial workflow: operator-level I/O trace (fails).}]
[Initial_Solver] -> single candidate
final:
  from collections import defaultdict
  def max_aggregate(stdata):
      aggregate = defaultdict(int)
      for key, value in stdata:
          aggregate[key] += value
      return max(aggregate.values(),
                 default=0)
tests FAIL: returns scalar total only,
            not the (name, total) pair
\end{lstlisting}

\paragraph{Test-time policy rollout ($0$ LLM tokens, $<45$\,ms).} TTO applies four grounded atomic edits from Table~\ref{tab:action-prims}:
\begin{lstlisting}[caption={Test-time edits: grounded atomic MorphFlow actions.}]
1. Fork(Initial_Solver, MultiCodeGenerate)
     3n/2e -> 4n/4e: add parallel branch
2. UpdateParam(MultiCodeGenerate,
               num_candidates=5)
     4n/4e -> 4n/4e: five prompt variants
3. Merge(Initial_Solver,
         CodeVerifierEnsemble)
     4n/4e -> 5n/5e: merge via verifier
4. Insert(CodeVerifierEnsemble,
          CandidateFallback)
     5n/5e -> 6n/6e: append fallback node
\end{lstlisting}

\paragraph{Optimized workflow ($1{,}874$ tokens, \texttt{PASS}).} Every intermediate graph remains a valid compilable DAG, and executing the finalized $6$-node workflow produces a verified tuple-returning solution:
\begin{lstlisting}[caption={Optimized workflow: operator-level I/O trace (passes).}]
Start -> {Initial_Solver,
          MultiCodeGenerate}
  -> CodeVerifierEnsemble
  -> CandidateFallback -> End  (6n, 6e)

[Initial_Solver] temp=0.0
  -> value-only candidate
[MultiCodeGenerate] num_candidates=5
  -> five prompt-variant candidates
[CodeVerifierEnsemble] runs public tests
  -> 3/5 pass, value-only candidate fails;
     selects tuple-returning candidate
[CandidateFallback] forwards passing code
final:
  from collections import defaultdict
  def max_aggregate(stdata):
      aggregate_scores = defaultdict(int)
      for name, score in stdata:
          aggregate_scores[name] += score
      return max(aggregate_scores.items(),
                 key=lambda x: x[1])
tests PASS
\end{lstlisting}

\section{Framework Extensibility and Limitations}
\label{sec:supp_extensibility}

\paragraph{Extending to tool-intensive and multimodal workflows.} Although our experiments focus on mathematical reasoning, code generation, and multi-hop reading comprehension to isolate topology optimization from external tool-engineering variance, MorphFlow already incorporates non-LLM tool and execution operators---\textsf{Test}, \textsf{CandidateFallback}, \textsf{TestRepairFallback}, and code-executing \textsf{Programmer}---within the same typed DAG compiler (Appendix~\ref{sec:supp_operators}). Extending the framework to multimodal or tool-intensive agentic workflows (where operators process images, documents, web retrieval, or environment observations) follows the same modular contract:
\begin{enumerate}
    \item \textbf{Typed modality and tool interfaces.} External tools and perceptual modules can be registered by declaring explicit input--output types (e.g., $\mathsf{Image}$, $\mathsf{DocChunk}$, $\mathsf{WebResult}$, $\mathsf{EnvObs}$), allowing the pre-screen mask and compiler to enforce producer--consumer compatibility without altering the constrained graph-editing MDP.
    \item \textbf{Architecture-preserving representation.} Because operator semantics enter the graph encoder through frozen sentence embeddings $\phi_{\text{sem}}(v)$ of natural-language role descriptions (Appendix~\ref{sec:supp_hyper}), newly registered tool or multimodal operators obtain semantic representations immediately, while extending the discrete type slot $\phi_{\text{type}}(v)$ and grounded catalogue $\mathcal{A}_{\mathrm{prim}}$ leaves the cross-attention encoder and node-slot indexing rule unchanged.
\end{enumerate}

\paragraph{Scope and limitations.} First, MorphFlow restricts candidate workflows to bounded series--parallel DAGs ($N_{\max}=10$) built from a predefined typed operator library; while this eliminates structural failures and enables fast LLM-free rollouts, it does not express cyclic multi-turn agent loops or synthesize unseen operator prompts from scratch. Second, because typed operator vocabularies and runtime proxies are domain-specific, transferring across substantially different task domains (e.g., math to code) requires offline policy retraining and population rebuilding, although learned policies and priors transfer zero-shot across datasets within the same domain (Appendix~\ref{sec:supp_transfer}). Exploring open-ended multimodal and interactive tool-use benchmarks under this typed graph-morphing paradigm is an important direction for future work.

\end{document}